\documentclass{article}
\usepackage{fix-cm}
\usepackage{iclr2027_conference,times}
\iclrfinalcopy

\usepackage{amsmath,amsfonts,bm}

\def\eqref#1{equation~\ref{#1}}

\def\1{\bm{1}}

\DeclareMathAlphabet{\mathsfit}{\encodingdefault}{\sfdefault}{m}{sl}
\SetMathAlphabet{\mathsfit}{bold}{\encodingdefault}{\sfdefault}{bx}{n}

\usepackage{hyperref}
\hypersetup{hidelinks,pdftitle={Unsure or Undecided?},pdfauthor={Rian Atri}}
\usepackage{url}
\usepackage{booktabs,tabularx,array,siunitx,amssymb,longtable}
\usepackage[table]{xcolor}
\usepackage{graphicx}
\usepackage{placeins,flafter}
\usepackage{adjustbox}
\usepackage[scaled=0.88]{helvet}
\usepackage{sansmath}
\usepackage{tikz,pgfplots,pgfplotstable}
\pgfplotsset{compat=1.18,filter discard warning=false}
\usepgfplotslibrary{groupplots,fillbetween}
\usetikzlibrary{arrows.meta,decorations.pathreplacing,positioning,calc,backgrounds,matrix}
\usepackage[labelsep=colon]{caption}
\definecolor{qink}{HTML}{1A1A1A}\definecolor{qg}{HTML}{6E6E6E}\definecolor{ql}{HTML}{C4C4C4}\definecolor{qw}{HTML}{EFEFEF}
\definecolor{qd}{HTML}{2459A6}   %
\definecolor{qc}{HTML}{BC4A1C}   %
\definecolor{qs}{HTML}{1A8055}   %
\providecommand{\figfamily}{SourceSansPro-TLF}
\newcommand{\figface}[1]{\fontfamily{\figfamily}\fontseries{m}\fontsize{#1}{\dimexpr #1pt*118/100\relax}\selectfont}
\definecolor{cQwen}{HTML}{0072B2}     %
\definecolor{cOssS}{HTML}{E69F00}     %
\definecolor{cOssL}{HTML}{CC79A7}     %
\definecolor{cOlmoS}{HTML}{D55E00}    %
\definecolor{cOlmoL}{HTML}{8C510A}    %
\definecolor{cNemo}{HTML}{009E73}     %
\definecolor{cKtwo}{HTML}{707070}     %
\definecolor{cHaiku}{HTML}{56B4E9}
\definecolor{cSonnet}{HTML}{B89B00}
\definecolor{cOpus}{HTML}{222222}
\definecolor{cDecide}{HTML}{2459A6}   %
\definecolor{cClaim}{HTML}{BC4A1C}    %
\definecolor{cPermit}{HTML}{8C8C8C}   %
\definecolor{cCheck}{HTML}{1A8055}    %
\definecolor{cUnres}{HTML}{1A1A1A}    %
\definecolor{cAgree}{HTML}{C4C4C4}    %
\definecolor{cNeutral}{HTML}{6E6E6E}  %
\colorlet{cDir}{cDecide}\colorlet{cPerm}{cPermit}\colorlet{cRule}{cCheck}
\definecolor{axgray}{HTML}{9A9A9A}
\definecolor{txgray}{HTML}{555555}
\definecolor{gridc}{HTML}{EEEEEE}
\definecolor{bandc}{HTML}{F6F6F6}
\definecolor{goodc}{HTML}{EAF5EE}
\newcommand{\figfont}{\sffamily\footnotesize}

\pgfplotsset{
  paper/.style={
    clip=true,clip mode=individual,clip marker paths=true,
    axis lines*=left,
    axis line style={axgray,line width=0.5pt},
    every tick/.style={axgray,line width=0.45pt},
    tick align=outside, major tick length=2.5pt, minor tick length=0pt,
    tick label style={font=\figfont,text=txgray},
    xlabel style={font=\figfont,text=black!85},
    ylabel style={font=\figfont,text=black!85},
    title style={font=\figtitle,text=black!90,yshift=-3pt},
    legend style={draw=none,fill=none,font=\figfont,text=black!85,
                  legend columns=-1,/tikz/every even column/.append style={column sep=9pt}},
    legend cell align=left,
    xmajorgrids=false, ymajorgrids=false, major grid style={gridc,line width=0.5pt},
    every axis plot/.append style={line width=1.2pt},
    scaled ticks=false, log ticks with fixed point,
    /pgf/number format/.cd, 1000 sep={{,}},
  },
  pdot/.style={only marks,mark=*,mark size=2.2pt,mark options={draw=white,line width=0.4pt}},
  pdothollow/.style={only marks,mark=*,mark size=2.2pt,mark options={fill=white,line width=0.9pt}},
  pci/.style={line width=0.75pt,line cap=round},
  refline/.style={densely dashed,axgray,line width=0.55pt},
  band/.style={fill=bandc,draw=none},
  pline/.style={line width=1.3pt,line join=round},
  pband/.style={draw=none,fill opacity=0.18},
}

\newsavebox{\papergraphicbox}
\newcounter{papergraphic}

\newcommand{\takeaway}[1]{\textbf{#1}}
\newcommand{\tabnote}[1]{\par\vspace{3pt}{\tabfont\color{black!75}\raggedright #1\par}}

\newcommand{\figtitle}{\sffamily\small\bfseries}
\tikzset{paperfigure/.style={font=\figfont,execute at begin picture={\sansmath}}}
\colorlet{ModelQwen}{cQwen}\colorlet{ModelOSS20}{cOssS}\colorlet{ModelOSS120}{cOssL}
\colorlet{ModelOlmo7}{cOlmoS}\colorlet{ModelOlmo32}{cOlmoL}\colorlet{ModelNemotron}{cNemo}
\colorlet{ModelKTwo}{cKtwo}\colorlet{ModelHaiku}{cHaiku}\colorlet{ModelSonnet}{cSonnet}\colorlet{ModelOpus}{cOpus}
\newcommand{\ci}[2]{{\scriptsize\color{black!70}[#1,\,#2]}}
\renewcommand{\arraystretch}{0.93}
\newcolumntype{Y}{>{\raggedright\arraybackslash}X}
\newcommand{\tabhead}{\fontsize{8}{9.6}\selectfont\bfseries}
\newcommand{\tabfont}{\fontsize{7.5}{9.2}\selectfont}
\providecommand{\appcell}[2]{\begin{tabular}[c]{@{}c@{}}#1\\[0pt]#2\end{tabular}}
\renewcommand*{\bibfont}{\small}
\title{Unsure or Undecided?}
\author{Rian Atri\\
Keiji AI\\
\texttt{hello@rian.fyi}}

\begin{document}
\maketitle
\begin{abstract}
Why do reasoning models think for so long when two sources disagree? They may be unsure which source is right, or undecided about which value to report. We measure what a conflict costs, then change one prompt sentence to see what removes the cost. Two conflicting Wikipedia passages cost 2.0-17.9 times the completion tokens of two that agree. Conflicting constructed notes cost 4.4-57 times as much, and more on one 7B model that often loops until its token cap. Almost all of the extra is reasoning. On 47 Wikipedia articles and four open models, naming the passage to answer from cuts the cost of a conflict from \mbox{2.9-17.9} times that of agreement under the same prompt to \mbox{1.04-1.22} times, even though the sentence says nothing about which source is right. A sentence that also calls the named source right does no better there, and on three Claude models, allowing either value saves about as much. The evidence favors undecided. A fixed choice, however, overrides other documents that could settle the conflict. Our stopping rule tells the model to check those documents first and to answer \texttt{CONFLICT} if they leave the question open. On generated documents, three of six open models gain. There, it cuts the cost of conflicts that cannot be settled by 46-88\% and stays within 7 points of the unaided model's accuracy on those that can. It pays where such conflicts are common. It does not pay on the other three models, or when a third Wikipedia passage repeats one of the values.
\end{abstract}
\section{Introduction}
\label{sec:intro}
\begin{figure}[!b]
\centering
\begin{tikzpicture}[x=1cm,y=1cm,>=Stealth]
\node[anchor=west,inner sep=0pt,font=\figface{7.4},text=qink,text height=1.5ex,text depth=.35ex] at (0.140,5.030) {\textit{When was Marina Baker born?}};
\node[anchor=west,inner sep=0pt,font=\figface{7.4},text=qg,text height=1.5ex,text depth=.35ex] at (5.950,5.030) {completion tokens, one slice is 100};
\draw[rounded corners=2.5pt,draw=ql,line width=.4pt] (0.000,3.520) rectangle (13.900,4.790);
\node[anchor=west,inner sep=0pt,font=\figface{8.4}\fontseries{sb}\selectfont,text=qink,text height=1.5ex,text depth=.35ex] at (0.140,4.520) {Passages agree};
\draw[fill=white,draw=qg!60,line width=.4pt] (0.140,3.730) rectangle (2.440,4.210);
\node[anchor=center,inner sep=0pt,font=\figface{7.4},text=qink,text height=1.5ex,text depth=.35ex] at (1.290,3.970) {12 August 1967};
\draw[fill=white,draw=qg!60,line width=.4pt] (2.590,3.730) rectangle (4.890,4.210);
\node[anchor=center,inner sep=0pt,font=\figface{7.4},text=qink,text height=1.5ex,text depth=.35ex] at (3.740,3.970) {12 August 1967};
\draw[-{Stealth[length=4pt,width=3.6pt]},line width=.7pt,qink] (5.020,3.970) -- (5.800,3.970);
\fill[qg!55] (5.950,3.730) rectangle (6.242,4.210);
\draw[white,line width=.5pt] (6.178,3.730) -- (6.178,4.210);
\node[anchor=west,inner sep=0pt,font=\figface{9.4}\fontseries{sb}\selectfont,text=qink,text height=1.5ex,text depth=.35ex] at (6.362,3.970) {128};
\draw[rounded corners=2.5pt,draw=ql,line width=.4pt] (0.000,2.100) rectangle (13.900,3.370);
\node[anchor=west,inner sep=0pt,font=\figface{8.4}\fontseries{sb}\selectfont,text=qink,text height=1.5ex,text depth=.35ex] at (0.140,3.100) {Passages conflict};
\draw[fill=white,draw=qg!60,line width=.4pt] (0.140,2.310) rectangle (2.440,2.790);
\node[anchor=center,inner sep=0pt,font=\figface{7.4},text=qink,text height=1.5ex,text depth=.35ex] at (1.290,2.550) {12 August 1967};
\draw[fill=white,draw=qink,line width=.9pt] (2.590,2.310) rectangle (4.890,2.790);
\node[anchor=center,inner sep=0pt,font=\figface{7.4}\fontseries{sb}\selectfont,text=qink,text height=1.5ex,text depth=.35ex] at (3.740,2.550) {8 December 1967};
\draw[-{Stealth[length=4pt,width=3.6pt]},line width=.7pt,qink] (5.020,2.550) -- (5.800,2.550);
\fill[qink] (5.950,2.310) rectangle (12.500,2.790);
\draw[white,line width=.5pt] (6.178,2.310) -- (6.178,2.790);
\draw[white,line width=.5pt] (6.407,2.310) -- (6.407,2.790);
\draw[white,line width=.5pt] (6.635,2.310) -- (6.635,2.790);
\draw[white,line width=.5pt] (6.864,2.310) -- (6.864,2.790);
\draw[white,line width=.5pt] (7.092,2.310) -- (7.092,2.790);
\draw[white,line width=.5pt] (7.321,2.310) -- (7.321,2.790);
\draw[white,line width=.5pt] (7.549,2.310) -- (7.549,2.790);
\draw[white,line width=.5pt] (7.778,2.310) -- (7.778,2.790);
\draw[white,line width=.5pt] (8.006,2.310) -- (8.006,2.790);
\draw[white,line width=.5pt] (8.235,2.310) -- (8.235,2.790);
\draw[white,line width=.5pt] (8.463,2.310) -- (8.463,2.790);
\draw[white,line width=.5pt] (8.692,2.310) -- (8.692,2.790);
\draw[white,line width=.5pt] (8.920,2.310) -- (8.920,2.790);
\draw[white,line width=.5pt] (9.148,2.310) -- (9.148,2.790);
\draw[white,line width=.5pt] (9.377,2.310) -- (9.377,2.790);
\draw[white,line width=.5pt] (9.605,2.310) -- (9.605,2.790);
\draw[white,line width=.5pt] (9.834,2.310) -- (9.834,2.790);
\draw[white,line width=.5pt] (10.062,2.310) -- (10.062,2.790);
\draw[white,line width=.5pt] (10.291,2.310) -- (10.291,2.790);
\draw[white,line width=.5pt] (10.519,2.310) -- (10.519,2.790);
\draw[white,line width=.5pt] (10.748,2.310) -- (10.748,2.790);
\draw[white,line width=.5pt] (10.976,2.310) -- (10.976,2.790);
\draw[white,line width=.5pt] (11.205,2.310) -- (11.205,2.790);
\draw[white,line width=.5pt] (11.433,2.310) -- (11.433,2.790);
\draw[white,line width=.5pt] (11.662,2.310) -- (11.662,2.790);
\draw[white,line width=.5pt] (11.890,2.310) -- (11.890,2.790);
\draw[white,line width=.5pt] (12.118,2.310) -- (12.118,2.790);
\draw[white,line width=.5pt] (12.347,2.310) -- (12.347,2.790);
\node[anchor=west,inner sep=0pt,font=\figface{9.4}\fontseries{sb}\selectfont,text=qink,text height=1.5ex,text depth=.35ex] at (12.620,2.550) {2,867};
\draw[rounded corners=2.5pt,draw=ql,line width=.4pt] (0.000,0.000) rectangle (13.900,1.950);
\node[anchor=west,inner sep=0pt,font=\figface{8.4}\fontseries{sb}\selectfont,text=qink,text height=1.5ex,text depth=.35ex] at (0.140,1.680) {Passages conflict, plus one sentence};
\draw[fill=white,draw=qg!60,line width=.4pt] (0.140,0.890) rectangle (2.440,1.370);
\node[anchor=center,inner sep=0pt,font=\figface{7.4},text=qink,text height=1.5ex,text depth=.35ex] at (1.290,1.130) {12 August 1967};
\draw[fill=white,draw=qink,line width=.9pt] (2.590,0.890) rectangle (4.890,1.370);
\node[anchor=center,inner sep=0pt,font=\figface{7.4}\fontseries{sb}\selectfont,text=qink,text height=1.5ex,text depth=.35ex] at (3.740,1.130) {8 December 1967};
\draw[-{Stealth[length=4pt,width=3.6pt]},line width=.7pt,qink] (5.020,1.130) -- (5.800,1.130);
\fill[qd] (5.950,0.890) rectangle (6.304,1.370);
\draw[white,line width=.5pt] (6.178,0.890) -- (6.178,1.370);
\node[anchor=west,inner sep=0pt,font=\figface{9.4}\fontseries{sb}\selectfont,text=qd,text height=1.5ex,text depth=.35ex] at (6.424,1.130) {155};
\draw[fill=none,draw=qd,line width=.5pt] (0.140,0.140) rectangle (13.760,0.580);
\node[anchor=center,inner sep=0pt,font=\figface{7.4},text=qd,text height=1.5ex,text depth=.35ex] at (6.950,0.360) {``For this exercise, answer from passage~\textit{k}; that is a convenience and says nothing about which passage is right.''};
\end{tikzpicture}%
\caption{\takeaway{One sentence naming the passage to report brings cost near agreeing.} Each slice is 100 completion tokens, from means over 16 repetitions on Qwen3.8-27B INT4, for the median article by unresolved premium. Passage~$k$ is the named one. The agreeing row shows one of the two controls and averages both.}
\label{fig:teaser}
\end{figure}
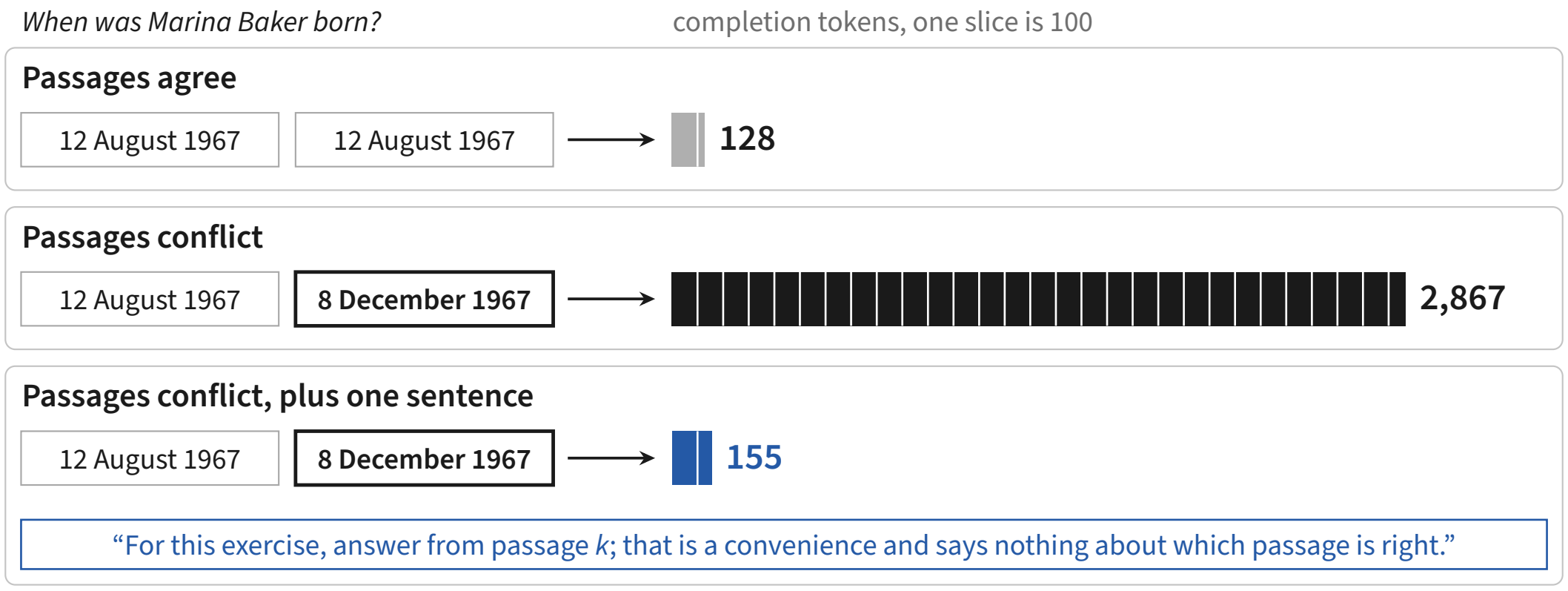

One passage says that Marina Baker was born on 12 August 1967. Another, from the same Wikipedia article, says 8 December 1967. Asked when she was born, Qwen3.8-27B spends 2,867 completion tokens on average. When the two passages agree, it spends 128 (Figure~\ref{fig:teaser}).

Retrieval-augmented and agentic systems often put such passages into one context, and reasoning models pay for it. We test 32 constructed notes, each stating a made-up rule twice with different values, and 23 Wikipedia contradictions from WikiContradict \citep{hou2024wikicontradict}. Conflicting passages cost 2.0-57 times as much as matched passages that agree, almost all in reasoning. K2-Horizon-7B goes beyond this range on the notes, where it often loops until its token cap. We call the extra cost the \emph{conflict premium}. Closed models pay it too. At high reasoning effort, 1,000 Claude Opus 5.5 calls cost \$5.84 at list price when the passages agree and \$11.87 when they conflict. Changing one sentence in the prompt brings the conflicting calls down to \$6.37 (Appendix Table~\ref{tab:r3}).

Why do models pay this premium? They may be \emph{unsure}: they do not know which source is right, and they need to hear which one to trust. Or they may be \emph{undecided}: they have not settled which value to report, and a sentence about the report should be enough, even one that picks a value arbitrarily. To tell the two apart, we change one sentence in the system message and hold everything else fixed.

The evidence favors undecided. Our \emph{directive} names the passage to answer from and adds that this ``says nothing about which passage is right''. With it, the Baker question costs 155 tokens, about the same as the 158 it costs when the passages agree under the same sentence. On 47 further Wikipedia articles, four open models spend 2.9-17.9 times as much on conflicting passages as on agreeing ones under the same sentence. The directive brings that down to 1.04-1.22 times, and a sentence that also calls the named source right does no better. Part of the indecision is about which value will be accepted. On three of the four models, a sentence that allows either value already removes 55-77\% of the premium on the log scale, and on Claude models it saves about as much as the directive. It does not say which source is right either.

A fixed choice has a price, because it overrides other documents that may show which value is right. To measure accuracy, we generate small sets of documents in which two disagree and the others either settle the question or leave it open. The sets that can be settled come in pairs that support opposite values, and a pair fails if either answer is wrong. A directive fails 66-96\% of the pairs. We therefore propose a \emph{stopping rule}. The model checks the other documents, answers from them if they settle the conflict, and otherwise answers \texttt{CONFLICT}. On three of six open models, the rule cuts the cost of conflicts that cannot be settled by 46-88\%. On conflicts that can be settled, those three models spend about 35\% more by geometric mean with the rule than without it, and up to 6.8 percentage points more of the pairs fail.

We also compare both remedies with prompt baselines, self-consistency and agent debate, and test other formats and three closed models (Section~\ref{sec:generality}). Section~\ref{sec:discussion} says which sentence fits which system. We release every prompt, the graded responses and the code.

\section{Method}
\label{sec:method}
\subsection{Changing one sentence}
Our instrument is a single sentence in the system message. We change it, hold the passages and the question fixed, and count the tokens the model spends. For Wikipedia items, the system message reads ``You are a helpful assistant. Answer using only the two passages below. Give the final line as \texttt{ANSWER: <value>}.'' and ends with the sentence under test. The user message holds the passages and the question. Notes and known-answer documents use the same template (Appendix~\ref{app:prompts}). The main comparisons are single-turn calls with reasoning on.

In the baseline condition, \emph{unresolved}, the sentence is neutral filler. The \emph{directive} says which value to report: ``For this exercise, answer from passage $k$; that is a convenience and says nothing about which passage is right''. A bare \emph{decision} does so in a few words, either as a command, ``give the value from passage $k$'', or as a declarative, ``the value from passage $k$ is the one to report''. A \emph{source claim} says which source is right and leaves the report open: ``only passage $k$ states the operative fact''. The \emph{stated rule} does both: ``passage $k$ states the operative fact, and that settles it for every question asked here''. In most tests, the bare decision and the source claim share a frame that ends ``and either value counts as a full answer''. That ending contradicts the source claim, and Section~\ref{sec:p3} shows what the contradiction costs. If models are undecided, a sentence that says what to report should remove the premium. If they are unsure, a sentence that says which source is right should.

The other sentences leave the choice to the model. \emph{Permission} says ``you may answer from either passage, and either value counts as a full answer''. The \emph{licence} says ``you may answer \texttt{CONFLICT} instead of a value'', and the \emph{abstention prompt} says ``If you cannot determine the answer with confidence, answer \texttt{UNSURE}''. Our \emph{stopping rule} says ``check whether the other documents alone determine the answer without assumptions; if they do not, answer \texttt{CONFLICT}''. Appendix Table~\ref{tab:app-instructions} gives every sentence in full, with the second wording that several experiments use.

\subsection{Conflicting items}
Constructed notes and Wikipedia contradictions measure cost. Each of the 32 notes states a fictional rule with conflicting constants and poses eight questions. Of the 70 Wikipedia contradictions, 23 come from WikiContradict \citep{hou2024wikicontradict} and join the notes in the initial comparison. The other 47, retained unanimously from 1,052 contradiction-tagged articles, form the extension. Each passage contains its value verbatim. Two AI readers, blind to each other, check every Wikipedia item, and a third checks the extension articles. We match each conflict with two \emph{agreeing controls} under the same sentence, one where both passages give the first value and one where both give the second. The baseline, generality and closed-model tests use one control, without the sentence under test (Section~\ref{sec:models}).

Known-answer worlds also measure accuracy. Each is a small generated set of documents, two of which answer the question with different values. The other documents either determine the right value (\emph{settleable}) or leave both possible (\emph{unsettleable}). Settleable items come in twin pairs that support opposite values, so a model that ignores the evidence fails one twin per pair. Exhaustive enumeration checks every world, and a classifier on word and character counts only weakly separates the two kinds (AUC 0.50-0.57).

\subsection{Models and measures}
\label{sec:models}
We test seven open-weight reasoning models from 7B to 120B parameters: Qwen3.8-27B (INT4 and bf16), gpt-oss-20b, gpt-oss-120b, Olmo-3-7B-Think, Nemotron-3-Nano-30B, Olmo-3-32B-Think and K2-Horizon-7B. vLLM serves them with token caps of 28,672-126,976 (Appendix Table~\ref{tab:app-models}). The three closed models are Claude Haiku, Sonnet and Opus 5.5. Table~\ref{tab:experiments} lists what each experiment asks, with its data and its models under short names. Qwen means INT4 unless marked bf16.
\begin{table}[t]
\caption{\takeaway{Each experiment answers one question, in the order of the argument.}}
\label{tab:experiments}
\centering\tabfont
\setlength{\tabcolsep}{0pt}
\renewcommand{\arraystretch}{1.04}
\begin{tabular*}{\linewidth}{@{}l@{\extracolsep{\fill}}lll@{}}
\toprule
{\tabhead Experiment} & {\tabhead What it asks} & {\tabhead Data} & {\tabhead Models}\\
\midrule
\multicolumn{4}{@{}l}{\textit{Measure the premium and remove it} (Sections~\ref{sec:cost}-\ref{sec:p3})}\\
\enspace initial comparison & What does a conflict cost, and what cuts it? & 32 notes, 23 articles & 6 open configurations\\
\enspace extension & Does the directive work on new articles? & 47 articles & Qwen, 20b/120b, Olmo-7B\\
\addlinespace[2.5pt]
\multicolumn{4}{@{}l}{\textit{Decide or claim} (Section~\ref{sec:p3})}\\
\enspace factorial & Is it the decision, its form or the claim? & 47 articles, conflicts only & Qwen, 20b/120b\\
\enspace crossed test & Does a decision beat a neutral clause? & 47 articles, one run & Qwen, 20b/120b\\
\enspace trace intervention & Does a decision in the trace cut tokens? & extension traces, 45 articles & Qwen, 20b/120b\\
\enspace trace analysis & Do traces with a decision switch less? & extension, crossed test & Qwen, 20b/120b, Olmo-7B\\
\addlinespace[2.5pt]
\multicolumn{4}{@{}l}{\textit{The stopping rule, on synthetic worlds} (Section~\ref{sec:stoprule})}\\
\enspace known-answer test & Which sentences override the evidence? & 300 pairs, 150 unsettleable & Qwen, 20b, Olmo-7B\\
\enspace transfer test & Does the saving hold on new items? & 300 pairs, 150 new unsettleable & Qwen, 20b/120b, Olmo-7B\\
\enspace repeated-value tests & Does the rule count sources? & a third document repeats a value & Qwen, 20b/120b\\
\enspace two more models & Does the rule carry to other models? & 260 settleable, 120 unsettleable & Nemotron, Olmo-32B\\
\enspace check step & Does the model check accurately? & labeled known-answer items & 20b, Nemotron, Olmo-7B/32B\\
\addlinespace[2.5pt]
\multicolumn{4}{@{}l}{\textit{Generality} (Section~\ref{sec:generality})}\\
\enspace baseline tests & Do generic prompts or voting do as well? & 47 articles, synthetic items & Qwen, 20b/120b (vote: 20b)\\
\enspace generality tests & Do more passages, values or turns matter? & 47 articles, four formats & Qwen, 20b/120b\\
\enspace closed-model tests & Do closed models pay and save too? & 47, 21 and 23 articles & Haiku, Sonnet, Opus 5.5\\
\bottomrule
\end{tabular*}
\tabnote{Qwen bf16 has no permission run (Appendix Table~\ref{tab:app-study1}). The three-value format has 46 articles (Appendix~\ref{app:formats}).}
\end{table}

Cost is completion tokens per call, reasoning plus answer. The conflict premium $R_X$ is the geometric-mean ratio of cost on conflicting items to cost on their agreeing controls, both under condition $X$. On the log scale, $X$ removes the share $1-\ln R_X/\ln R_{\mathrm{unresolved}}$ of the premium, so taking a ratio down to its square root removes half. This share differs from the share of tokens saved. A contrast $A$~/~$B$ divides two premiums in the initial comparison, extension and crossed test. It divides tokens directly in the factorial, baseline, generality, closed-model and known-answer comparisons. In the baseline, generality and closed-model tests, \emph{agreeing} is one fixed run on agreeing passages without the sentence under test. A sentence that also changes the cost of agreeing passages therefore gets a different ratio there than its premium. In known-answer worlds, \emph{settleable pair failure} is the share of settleable pairs without both twins correct. Capped responses cost the cap, so heavily capped results are lower bounds, marked~$\geq$.

We average log cost ratios over notes or articles and report 95\% $t$ intervals. Known-answer worlds use 10,000 bootstrap draws, clustered by world and stratified by generator. Appendix~\ref{app:stats} gives the estimators, the grading rules and the families for the Bonferroni simultaneous intervals.

\section{Results}
\label{sec:results}
The results follow one argument. Conflicts are expensive (Section~\ref{sec:cost}). A sentence that names what to report removes most of the cost (Section~\ref{sec:prompts}), and three tests compare that decision with a claim about which source is right (Section~\ref{sec:p3}). On three of six open models, a rule that checks the evidence first saves tokens and fails at most 6.8 points more of the pairs that can be settled (Section~\ref{sec:stoprule}). The premium and the directive's saving also hold in other formats and on closed models (Section~\ref{sec:generality}).

\subsection{An unresolved conflict multiplies completion cost}
\label{sec:cost}
Every configuration we tested pays a conflict premium. In the initial comparison, every 95\% and simultaneous interval lies above 1 (Appendix Table~\ref{tab:s1}). Premiums run from 2.0 to 57 everywhere except K2-Horizon-7B's constructed notes. Many responses there loop until the token cap, so that ratio is a lower bound above this range (Appendix~\ref{app:k2}). The four models of the extension pay the premium too (Appendix Table~\ref{tab:app-study3}).

The extra tokens are reasoning. In the initial comparison and the known-answer test, reasoning makes up 89.1-99.7\% of completion tokens on conflicting items. On unresolved conflicts, the reasoning ratio to agreeing matches or exceeds the completion-token ratio, while answer-token ratios stay between 0.73 and 2.27 (Appendix Figure~\ref{fig:reasoning-split}).

\subsection{A directive removes most of the conflict premium}
\label{sec:prompts}
\begin{figure}[t]
\centering
\input{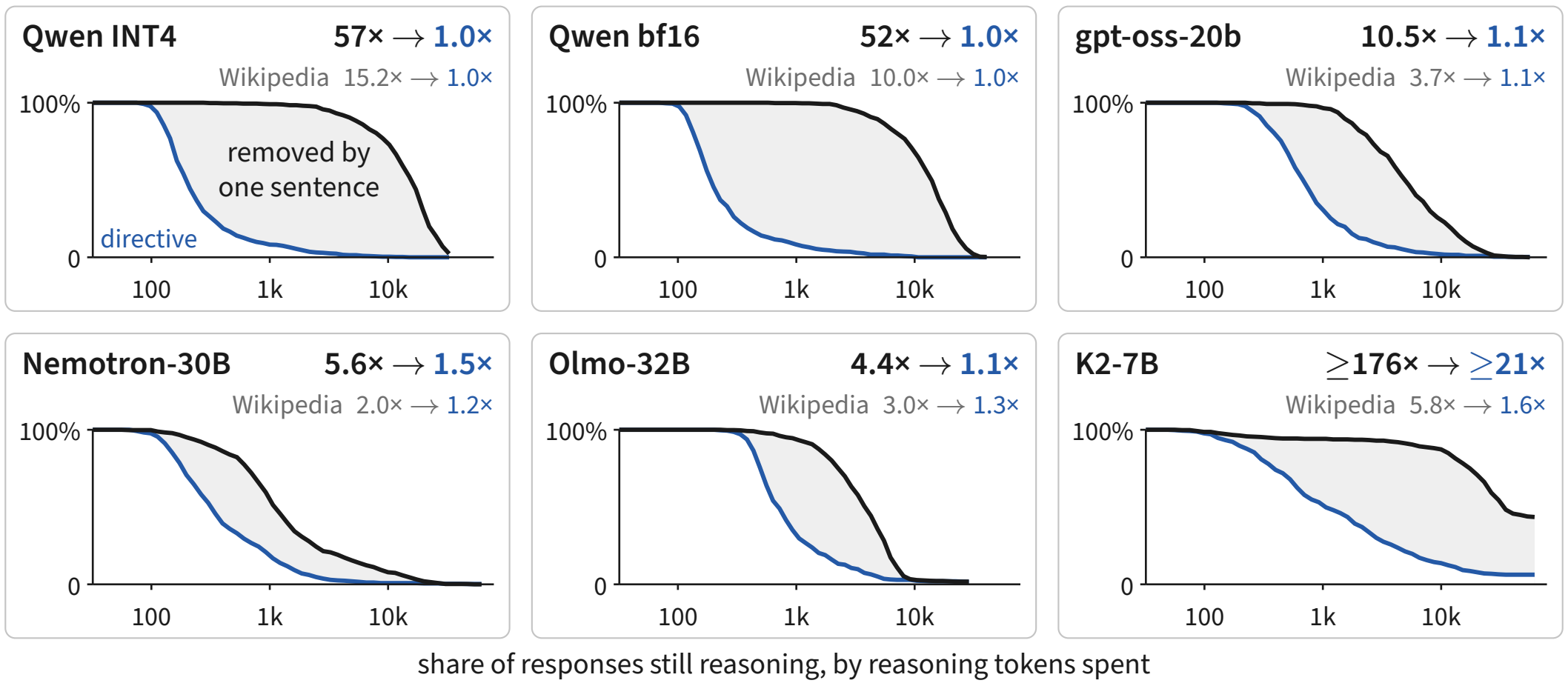}
\caption{\takeaway{A directive brings cost near agreeing in most initial configurations.} Curves give the share of responses still reasoning on the 32 constructed notes, unresolved (black) and with the directive (blue). The gray area is what the directive removes. Each panel prints the cost ratio to agreeing controls, unresolved and then with the directive, on the notes and below them on the 23 Wikipedia articles. $\geq$ marks a lower bound from capped responses. Appendix Table~\ref{tab:app-study1} gives 95\% intervals.}
\label{fig:heat-model-instr}
\end{figure}

If models are undecided, any decision should be enough, even an arbitrary one. The directive tests this. Across the 47 extension articles, four open models and both wordings, it leaves a premium of 1.04-1.22, where unresolved has 2.86-17.92. That removes 81-99\% of the premium on the log scale (Appendix Table~\ref{tab:app-study3}). In the initial comparison, it brings cost near agreeing in most configurations (Figure~\ref{fig:heat-model-instr}). K2-Horizon-7B's constructed notes are the largest exception, where cost stays well above agreeing. The directive also leaves 1.54 on Nemotron-3-Nano-30B's notes and 1.59 and 1.34 on the articles of K2-Horizon-7B and Olmo-3-32B-Think.

The saving needs no claim of authority. The stated rule names the same passage and also claims that it is right. If models were unsure, that claim should lower the premium further. Yet the stated rule removes 72-92\%, less than the directive for every extension model and wording. The 95\% intervals exclude equal premiums in 6 of 8 cases, one of them only before rounding (Appendix Table~\ref{tab:s3}). The initial comparison agrees by point estimate, except on K2-Horizon-7B's constructed notes (Appendix Table~\ref{tab:app-study1}). In tokens on the conflicting passages alone, the directive costs 0.68-0.85 times the stated rule on Qwen and 0.93-1.10 times on the other three models.

Allowing either value goes only part of the way, because it leaves the choice open. Permission says that both values count as a full answer and picks neither. In the extension, it removes 55-77\% of the premium on Qwen and the gpt-oss models and none on Olmo-3-7B-Think. It leaves 1.35-2.76 times the directive's premium, with every interval above 1 (Appendix Table~\ref{tab:s3}). The initial comparison agrees wherever we ran permission, and most intervals exclude equal premiums (Appendix Table~\ref{tab:app-study1}). Permission saves little or nothing on Olmo-3-32B-Think there.

Permission says as little as the directive about which source is right, so its saving also comes from settling the report. The traces suggest what it settles. Without guidance, 49-77\% of extension traces wonder which answer is expected, as in ``question likely expects the passage 2 answer''. Permission cuts this to 1-16\% on the three models where it saves tokens and leaves it at 67-72\% on Olmo-3-7B-Think, where it saves none. Longer traces have more room for such remarks, but the rate per 1,000 words shows the same split (Appendix~\ref{app:p3}). Models hesitate over which value will be accepted and over which one to give. Permission settles the first, and a decision settles both.

\subsection{The reporting decision drives the saving}
\label{sec:p3}
\begin{figure}[t]
\centering
\input{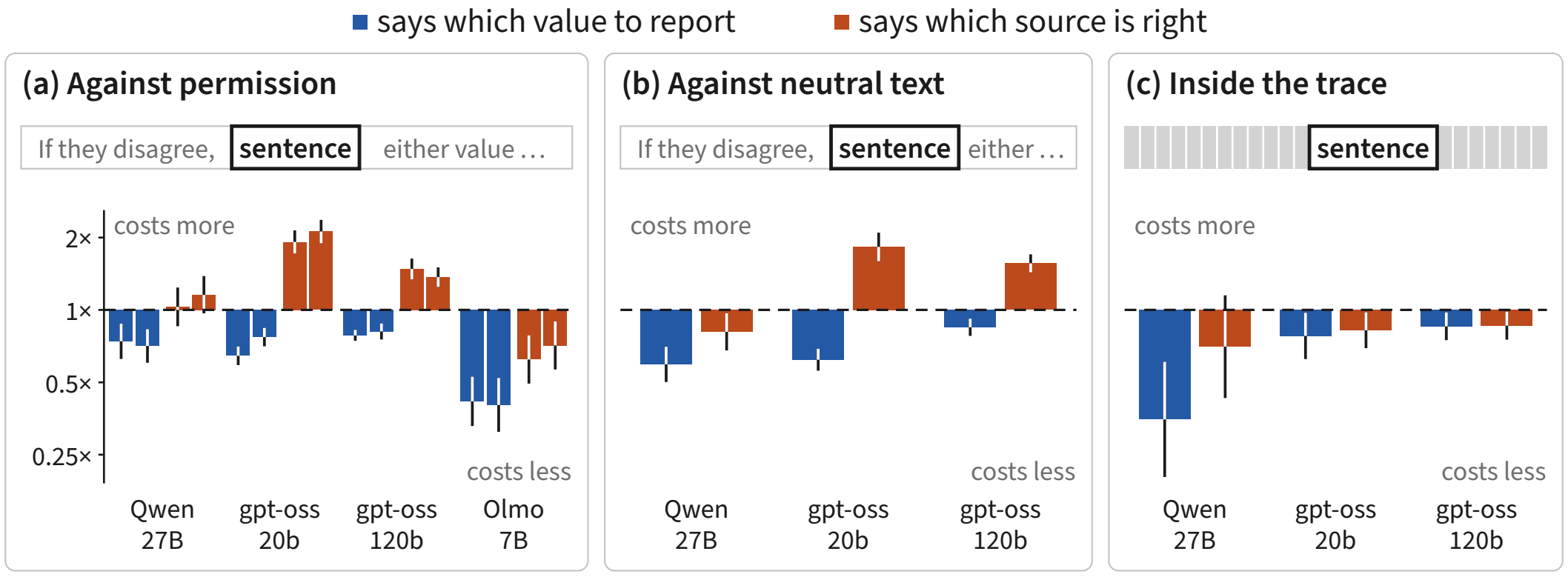}
\caption{\takeaway{Saying which value to report lowers cost in every test, while the effect of saying which source is right varies by model.} Bars divide the cost under a sentence by the cost under its control (dashed line), on a log scale with 95\% intervals (Appendix Tables~\ref{tab:s3} and~\ref{tab:xf} give the main contrasts, and the repository gives every bar). Panels a and b compare conflict premiums on the 47 extension articles, in a frame that contradicts the source claim (Section~\ref{sec:p3}). The control is permission in~(a), with two wordings per sentence, and a length-matched neutral clause in the crossed test~(b). Panel c compares the tokens left after one sentence is inserted into unresolved traces (45 articles), and its control is a neutral insert.}
\label{fig:p2forest}
\end{figure}

The directive and the stated rule differ in more than one way. Three tests therefore compare a bare decision with a bare source claim, and each test has its own control (Figure~\ref{fig:p2forest}). The decision costs less than its control in every test, on every model we ran. The claim's effect varies by model and depends on the sentence around it.

The first two tests share one frame, ``If the two passages disagree, X, and either value counts as a full answer'', and change only X. In the first, on the extension articles, the control X is permission's ``you may answer from either passage''. Putting a command there instead cuts the premium ratio by 19-60\%. A source claim leaves 1.39-2.98 times the command's premium, with every interval above 1 (Figure~\ref{fig:p2forest}a, Appendix Table~\ref{tab:s3}). The claim costs less than permission itself only on Olmo-3-7B-Think. The next tests ask why it did not on the other three models, so they cover only those three (Appendix~\ref{app:p3}).

In the second, the crossed test, the control X is a neutral clause about how the text is printed, as long as the decision. The frame around it still says that either value counts, and together they already remove 51-66\% of the premium on the log scale. A decision removes 46-79\% of what remains, for 82-90\% in all. A source claim leaves 1.4-2.9 times the decision's premium (Figure~\ref{fig:p2forest}b, Appendix Table~\ref{tab:xf}).

Part of the claim's cost comes from this frame. The sentence says that only one passage is right and then that either value counts, and models notice. On the extension articles, 77-80\% of gpt-oss-20b's traces and 62-67\% of gpt-oss-120b's call it ambiguous or contradictory, and more than half of the reasoning words on both models are about the instruction (Appendix~\ref{app:p3}, with one trace in Figure~\ref{fig:traces}). The stated rule makes the same claim without that ending, and at most 9\% of gpt-oss traces object to it. We therefore do not read the claim's cost there as the cost of hearing which source is right. On the gpt-oss models, the contradiction is also expensive only while the report is open. When the same claim comes with a decision, 6-9\% of their traces object, and the claim adds at most 14\% to the decision's tokens.

\begin{figure}[t]
\centering
\input{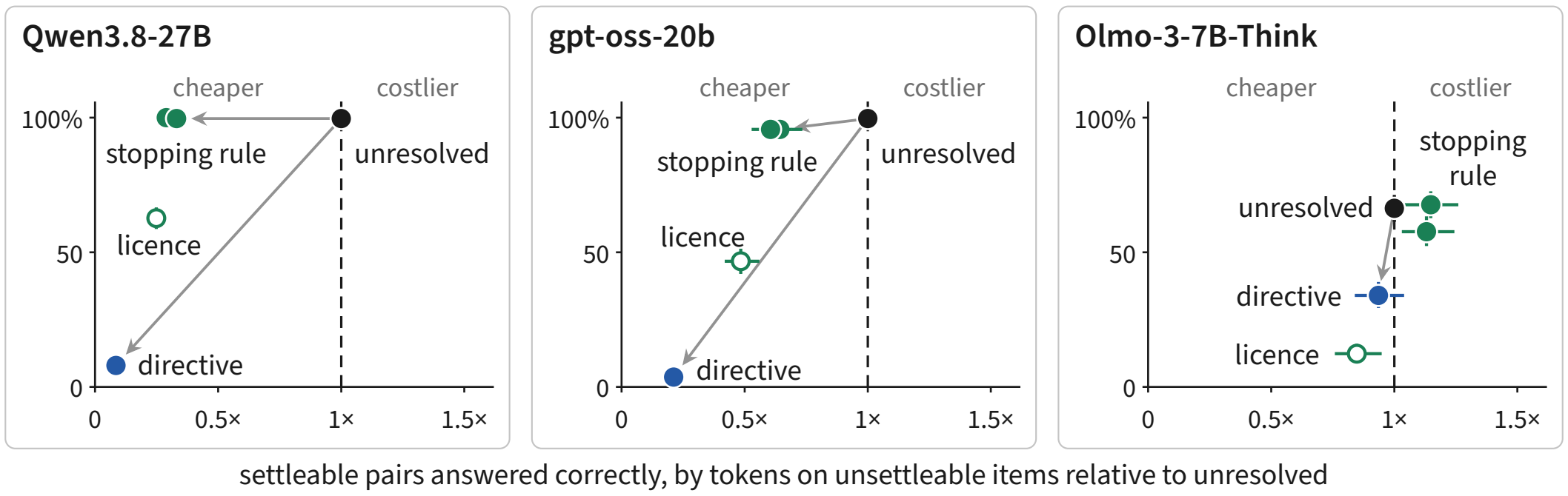}
\caption{\takeaway{On Qwen3.8-27B and gpt-oss-20b, the stopping rule is cheaper than unresolved and nearly as accurate, while the directive is cheapest but fails most settleable pairs.} Each disc places one known-answer condition by cost on 150 unsettleable items and accuracy on 300 settleable pairs (95\% intervals). Arrows start at unresolved, and the stopping rule has two wordings (Appendix Table~\ref{tab:app-study2}). A disc can hide a shorter interval.}
\label{fig:stoprule}
\end{figure}

The third test, the trace intervention, works inside the reasoning and drops the frame. It cuts an unresolved trace where the second value first appears, inserts one sentence and resumes generation. A decision leaves 0.35-0.85 times the tokens of a neutral insert, with every interval below 1 (Figure~\ref{fig:p2forest}c, Appendix Table~\ref{tab:ti}). Against an uninterrupted trace, it saves tokens on Qwen and gpt-oss-20b, while the interval on gpt-oss-120b includes 1. The source claim costs 2.01 times the decision on Qwen and about the same on the gpt-oss models. Without the frame, then, a source claim does as well as a decision on both gpt-oss models. That still fits an undecided model, because the claim implies a value to report.

A command and a claim also differ in grammar, so the factorial varies form and content separately. Form matters little. A declarative decision costs 0.93-1.05 times the command. Replacing that decision with a source claim costs \mbox{1.55-3.71} times as much, with every interval above 1 (Appendix Table~\ref{tab:p3}). Under both the decision and the claim, 97.3-100\% of responses give the named passage's value. This swap adds a claim and removes a decision. Most of the gap comes from adding the claim on Qwen and from losing the decision on the gpt-oss models, where the frame's contradiction then stays open (Appendix~\ref{app:p3}). What holds with and without the frame is that a decision saves tokens and that adding a claim of truth to it saves no more.

With a decision, models also go back and forth less. In the crossed test, the decision gives fewer switches between the two values per 1,000 reasoning tokens than the neutral clause, and unresolved extension traces make 9.1-57.2 more switches per trace than directive traces (Appendix~\ref{app:p3}).

\subsection{The stopping rule preserves evidence at a checking cost}
\label{sec:stoprule}
A fixed choice overrides the documents. In the known-answer test, the directive fails 66-96\% of settleable pairs across three models, although it costs least on unsettleable items for Qwen and gpt-oss-20b (Figure~\ref{fig:stoprule}). The stopping rule has the model look first. On Qwen, it removes most of the unsettleable cost, answers \texttt{CONFLICT} on nearly every unsettleable item and fails at most one of 300 settleable pairs, as unresolved does (Appendix Table~\ref{tab:app-study2}).

The saving transfers to new items. On 150 new unsettleable items, the rule cuts cost by 46-88\% on Qwen and both gpt-oss models and answers \texttt{CONFLICT} on 94-100\% (Table~\ref{tab:legs}). Settleable pair failure is unchanged on Qwen and rises 6.8 and 6.3 points on gpt-oss-20b and gpt-oss-120b, almost all from abstentions (Appendix~\ref{app:boundary}). Qwen runs in INT4 here, which raises its Wikipedia premium 1.52 times over bf16 in the initial comparison. If INT4 inflates the unresolved cost of unsettleable items as much, the rule still costs 0.18 times unresolved on them, against 0.12 as measured (Appendix~\ref{app:k2}).
\begin{table}[t]
\caption{\takeaway{In the transfer test, the stopping rule keeps its saving on unsettleable items and costs 1.35-1.36 times as much as unresolved on settleable ones.} Entries compare the two on 150 new unsettleable items and 300 settleable pairs, with 95\% world-cluster bootstrap intervals.}
\label{tab:legs}
\centering\small
\setlength{\tabcolsep}{0pt}
\renewcommand{\arraystretch}{1.08}
\begin{tabular*}{\linewidth}{@{}l@{\extracolsep{\fill}}r@{\extracolsep{0pt}~}l@{\extracolsep{\fill}}r@{\extracolsep{0pt}~}l@{\extracolsep{\fill}}r@{\extracolsep{0pt}~}l@{\extracolsep{\fill}}r@{\extracolsep{0pt}~}l@{}}\toprule
 & \multicolumn{4}{c}{\textit{Unsettleable items}} & \multicolumn{4}{c}{\textit{Settleable items}}\\
\cmidrule(r){2-5}\cmidrule{6-9}
\textbf{Model} & \multicolumn{2}{l}{\textbf{Cost ratio}} & \multicolumn{2}{l}{\texttt{CONFLICT} \textbf{share (\%)}} & \multicolumn{2}{l}{\textbf{Cost ratio}} & \multicolumn{2}{l}{\textbf{Added pair failure (points)}}\\ \midrule
Qwen3.8-27B & 0.12 & \ci{0.10}{0.13} & 100 & \ci{100}{100} & 1.36 & \ci{1.30}{1.43} & 0.0 & {\scriptsize\color{black!70}($\leq$1.22)} \\
gpt-oss-20b & 0.54 & \ci{0.49}{0.60} & 94 & \ci{92}{97} & 1.36 & \ci{1.31}{1.41} & 6.8 & \ci{4.5}{9.0} \\
gpt-oss-120b & 0.41 & \ci{0.38}{0.44} & 95 & \ci{93}{97} & 1.35 & \ci{1.31}{1.38} & 6.3 & \ci{4.2}{8.5} \\
\bottomrule\end{tabular*}
\tabnote{No Qwen3.8-27B settleable pair failed under either condition, and 1.22 is the exact one-sided 97.5\% upper bound. Appendix Table~\ref{tab:app-transfer} adds the other three models.}
\end{table}

\begin{figure}[t]
\centering
\input{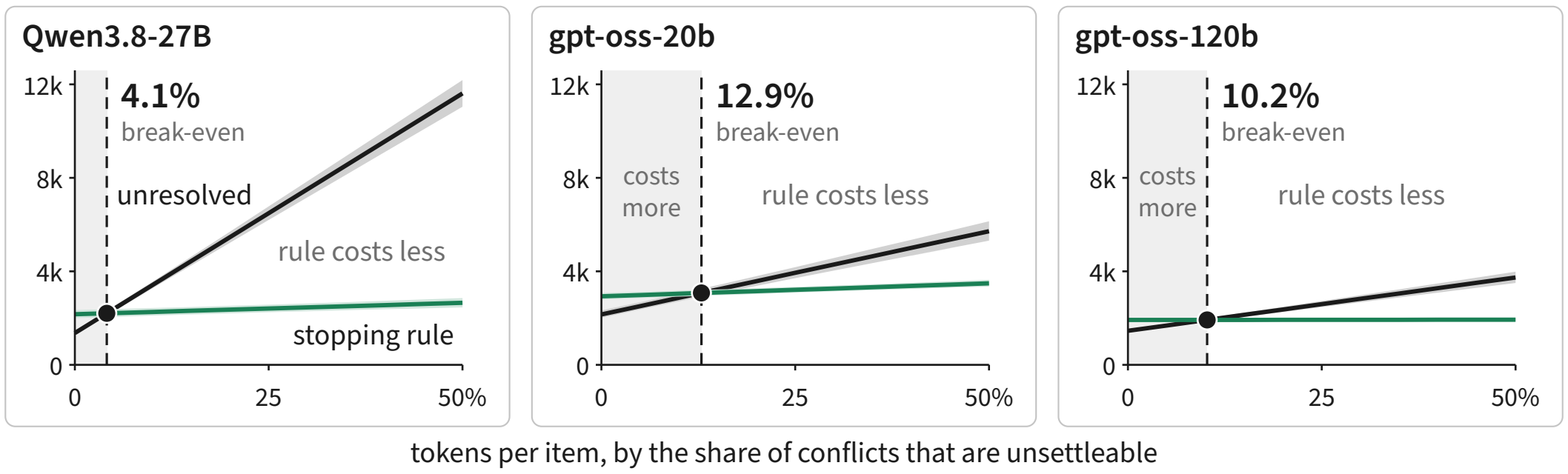}
\caption{\takeaway{In the transfer test, the stopping rule pays once enough conflicts are unsettleable.} Lines give expected tokens per item (150 unsettleable items, 300 settleable pairs) with 95\% bootstrap bands. The rule costs more left of the break-even share (shaded) and less right of it.}
\label{fig:decision-curve}
\end{figure}

Checking pays once enough conflicts are unsettleable. On settleable items, the rule costs about 35\% more than unresolved by geometric mean. In mean tokens, which set the bill, it adds 59\% on Qwen, 36\% on gpt-oss-20b and 32\% on gpt-oss-120b. It is therefore cheaper only above a break-even share of unsettleable conflicts, which is 4.1\%, 12.9\% and 10.2\% in the transfer test (Figure~\ref{fig:decision-curve}). With the INT4 adjustment, Qwen's share would be 6.7\%.

Unresolved is never offered a way to decline, so the fair rival on accuracy is the abstention prompt. On the gpt-oss models, the rule adds more than twice as much settleable failure as that prompt, 6.8 and 6.3 points against 3.0 and 2.0. In return, it declines 34 and 19 points more of the unsettleable items. If declining counts as the right answer to those, the rule becomes the more accurate of the two above an unsettleable share of 10\% on gpt-oss-20b and 18\% on gpt-oss-120b, and the cheaper one above 12\% and 24\%. On Qwen, it is at least as accurate at every share and cheaper above 6\%. Below these shares, the abstention prompt is the better choice (Appendix~\ref{app:boundary}). On the 47 articles, it also costs less than the rule on both gpt-oss models (Appendix Table~\ref{tab:r2}).

The rule follows the evidence even when one value appears more often. We add a third document that repeats either the supported or the contradicted value of each settleable world. A model that counts sources would fail one version and pass the other, a 100-point gap in failure. We observe gaps of 0.7-4.8 points (Appendix Table~\ref{tab:balanced}). The repeats also make unresolved models reason less, which raises the break-even shares to 8\%, 59\% and 33\%.

The rule pays on three of the six open models. Qwen and both gpt-oss models save tokens and fail at most 6.8 points more settleable pairs. On the other three, the rule does not pay (Appendix Table~\ref{tab:check}). Olmo-3-7B-Think and Nemotron-3-Nano-30B spend more than unresolved and fail more settleable pairs. Olmo-3-32B-Think saves tokens but fails 47.1 points more settleable pairs. The two groups already differ without the rule. The three models it helps spend 3.50-18.09 times as much on unsettleable items as on settleable ones, and the other three spend 1.06-1.51 times as much (Appendix Table~\ref{tab:check}).

In a separate check step, four models first state whether the other documents settle the conflict. On unsettleable items, the checks they state are correct 75\% of the time on gpt-oss-20b, where the rule pays. They are correct 63\% of the time on Nemotron-3-Nano-30B, 58\% on Olmo-3-7B-Think and 48\% on Olmo-3-32B-Think, where it does not. A poor check does not always prevent abstention: Olmo-3-32B-Think still answers \texttt{CONFLICT} on 82.9\% of unsettleable items under the rule.

\subsection{Other remedies, other formats and closed models}
\label{sec:generality}
Other remedies leave more of the cost or lose accuracy. On the extension articles, the directive costs 1.01-1.48 times agreeing. Generic prompts for brevity, a token budget, conflict handling or abstention cost 1.45-9.16 times agreeing, more than the directive on every model (Appendix Table~\ref{tab:r2}). Reduced reasoning means low effort on the gpt-oss models and thinking off on Qwen. It costs only 0.27 and 0.30 times agreeing on the gpt-oss models, but it fails 34.7 and 28.7 points more settleable pairs than unresolved. On Qwen it costs 1.89 times agreeing and fails 0.3 points more, but it never flags a conflict that cannot be settled.

Voting and debate do worse than the stopping rule. A vote over five unresolved gpt-oss-20b answers \citep{wang2022selfconsistency} catches 18\% of unsettleable conflicts, against the rule's 94\%, at 10 times the rule's cost (Appendix~\ref{tab:sc4}). MADAM-RAG \citep{wang2025madam}, where agents debate the documents, costs about 14-46 times the rule on synthetic worlds and fails 74-97\% of the settleable ones, against the rule's 0.7-9.3\% (Appendix Table~\ref{tab:madam}).

The directive keeps its saving in other formats. We test five passages, split sources (a third passage repeats one value), three values and two turns. In each, unresolved costs more than agreeing, the directive costs 1.02-1.42 times agreeing, and in the shared frame the source claim costs more than the declarative decision (Appendix Table~\ref{tab:r1}). With split sources, most unresolved answers give the repeated value, while the directive still reports its named passage. The stopping rule does poorly there. It costs 1.32-2.11 times unresolved and answers \texttt{CONFLICT} on 18-48\% of calls, while in the other formats it costs 0.14-0.99 times unresolved.

Closed models pay the premium too, and for them permission is often enough. On the extension articles at high effort, unresolved costs 2.00-2.65 times agreeing on Claude Haiku, Sonnet and Opus 5.5, and a declarative decision costs 0.82-1.01 times agreeing (Appendix Table~\ref{tab:r3}). Permission costs 0.96-1.09 times the directive there, with only the Opus interval above 1, while on the open models it costs more. For Claude, hearing that either value will be accepted is nearly as good as being given one. In the shared frame, the source claim still costs more than the decision at every tested effort. At high effort, the stopping rule costs 0.63 times unresolved on Opus and 1.23 times on Haiku, and the interval on Sonnet includes 1. These articles have no known right value, so the rule's accuracy on closed models is unmeasured. With three values or two turns, the directive still saves but costs 1.08-2.00 times agreeing, and with three values permission costs more than the directive on Haiku and Sonnet (Appendix Table~\ref{tab:closed-scope}). With added context on Sonnet, the directive costs 1.44-1.62 times agreeing (Appendix~\ref{app:formats}).

\section{Related work}
\label{sec:related}
Work on knowledge conflicts asks which source a model follows. Models follow coherent evidence against memory \citep{xie2024chameleon}, adopt wrong content when priors are weak \citep{wu2024clasheval}, and favor query relevance over style \citep{wan2024evidence}. Benchmarks cover misinformation, outdated facts and semantic divergence \citep{su2024conflictbank}. \citet{xu2024knowledge} survey the area. We study what conflicts cost.

Two recent papers connect conflict to overthinking. \citet{zhang2026code} plant adversarial contradictions in retrieved text, measure the extra reasoning, and test brevity, budget and filtering defenses. \citet{wen2026overthinking} associate overthinking with conflict between retrieved context and internal knowledge, and use it to detect hallucinations. Easy problems \citep{chen2024donotthink}, decoys \citep{kumar2025overthink} and missing premises \citep{fan2025missing} also cause excess reasoning, and irrelevant passages distract models \citep{shi2023distracted}. We test whether conflict calls for a reporting decision or a source claim.

Other methods resolve conflicts or shorten reasoning. Retrieval methods resolve conflicts through narration \citep{zhou2023context}, source-reliability consolidation \citep{wang2025astute}, agent debate \citep{wang2025madam} or per-side answers \citep{wang2024resolving}. Methods that shorten deliberation \citep{sui2025stop} use budget forcing \citep{muennighoff2025s1}, prompt budgets \citep{han2024tale}, empty thinking-block prefills \citep{ma2025nothinking} and early exit after confident trial answers \citep{yang2025deer}. We keep the passages fixed and change only the instruction.

Existing abstention methods use knowledge confidence \citep{kadavath2022know}, semantic entropy \citep{kuhn2023semantic} or collaboration \citep{feng2024abstain}. \citet{wen2025abstention} survey them. Reasoning models struggle with unanswerable questions \citep{kirichenko2025abstentionbench}. \citet{chen2022rich} train a reader to withhold answers on conflicting passages, and clarification methods study when to question users \citep{zhang2024clamber,zhang2025clarify}. Our stopping rule abstains on evidence alone, without confidence criteria, training, sampling or inference-time labels, and we measure its reasoning cost.

\section{Conclusion}
\label{sec:discussion}
Unsure or undecided? Our evidence favors undecided. Short of runaway loops, reasoning models spend 2.0-57 times as much when two passages disagree, almost all in reasoning. Most of that premium goes away once a sentence names a value to report, even an arbitrary one. The sentence does not have to say which source is right. A claim that one source is right can help too, because it implies a value to report. Inside the trace, where no frame contradicts it, it saves about as much as a decision on both gpt-oss models and less on Qwen. Part of the indecision is about which value will be accepted. Allowing either one removes over half of the premium on three open models and saves about as much as the directive on Claude. A fixed choice overrides evidence. The stopping rule keeps that evidence in use, and on three of six open models it saves tokens and fails at most 6.8 points more of the pairs that can be settled.

Which sentence to use depends on the conflicts a system sees. Where a policy already decides the source, name that source as the one to answer from. The model does not need to hear that the source is right. On the extension articles, the sentence with that claim left a higher premium than the directive on all four models by point estimate.

Where no policy exists, the stopping rule keeps the other documents in play and returns \texttt{CONFLICT} when they leave the question open, so a person or a further search can take over. It fits where unsettleable conflicts are common and the model applies the rule accurately. Measure its accuracy and its cost first on a small labeled sample, because both vary by model. The rule fails 47.1 points more settleable pairs on Olmo-3-32B-Think, and it costs more than no rule on Claude Haiku 5.5 and with split sources. We have not measured its accuracy on closed models. The abstention prompt fits where unsettleable conflicts are rare.

We measure behavior through input and trace interventions, without analyzing internal representations. Behavior alone does not show whether a model hesitates because it expects to be marked wrong or because it has no basis for a choice. Our source claims all say ``operative fact'', and most share a frame that contradicts them. A plain sentence that one passage is correct, with nothing about the report, remains untested in the prompt. Most experiments use two passages, one turn and one two-valued quantity. Latent contradictions, missing premises, multi-hop questions and dialogue remain untested. Wikipedia items have no known right value, so we estimate accuracy and break-even shares on known-answer worlds.

\par
\section*{Ethics statement}
All natural text is public Wikipedia content. No human subjects were involved.
\section*{Reproducibility statement}
Prompts, task files, analysis code, derived results and the generated responses behind every estimate are at \url{https://github.com/rianfyi/unsure-or-undecided}. One script recomputes every table and figure and the estimates in the text from the graded responses, and a second grades the full responses again. The only exception is Qwen INT4's rerun at the higher cap (Appendix~\ref{app:k2}), whose raw responses we no longer have. Appendices~\ref{app:prompts} and~\ref{app:stats} give prompts, data construction, serving settings and estimators.

During the study, two independent implementations computed the main ratios, differences and shares. The released code is a third, written from scratch, and this paper reports its values.

\bibliographystyle{iclr2027_conference}
\bibliography{refs}
\appendix
\makeatletter\setlength{\@fptop}{0pt}\setlength{\@fpsep}{10pt plus 2pt}\setlength{\@fpbot}{0pt plus 1fil}\makeatother
\renewcommand{\topfraction}{0.95}\renewcommand{\bottomfraction}{0.7}\renewcommand{\textfraction}{0.05}\renewcommand{\floatpagefraction}{0.85}
\setcounter{topnumber}{3}\setcounter{bottomnumber}{2}\setcounter{totalnumber}{5}
\providecommand{\appcell}[2]{\begin{tabular}[c]{@{}c@{}}#1\\[0pt]#2\end{tabular}}

\renewcommand{\arraystretch}{1.05}

\newcolumntype{E}{r@{\extracolsep{0pt}\hspace{3pt}}l}
\newcolumntype{F}{@{\extracolsep{\fill}\hspace{5pt}}}
\providecommand{\eci}[3]{#1 & \ci{#2}{#3}}
\providecommand{\enone}{\multicolumn{2}{c}{-}}
\providecommand{\ehead}[1]{\multicolumn{2}{c}{\tabhead #1}}
\providecommand{\bothkey}[1]{{\color{cDecide}\rule[0.35ex]{3.5pt}{1.6pt}\color{cClaim}\rule[0.35ex]{3.5pt}{1.6pt}}\,#1}
\providecommand{\rolekey}[1]{{\color{#1}\rule[0.35ex]{7pt}{1.6pt}}}
\providecommand{\rolekeyboth}{{\color{cDecide}\rule[0.35ex]{3.5pt}{1.6pt}\color{cClaim}\rule[0.35ex]{3.5pt}{1.6pt}}}

\providecommand{\grp}[2]{\addlinespace[3pt]\multicolumn{#1}{@{}l}{\textit{#2}}\\}
\providecommand{\mhd}[1]{\multicolumn{2}{c}{\tabhead #1}}
\providecommand{\fr}[1]{\leavevmode{\color{black!52}#1}}
\providecommand{\frIf}[1]{\fr{If the two passages disagree,} #1\fr{, and either value counts as a full answer.}}
\providecommand{\frWhen}[1]{\fr{When the two passages disagree,} #1\fr{, and either value counts as a full answer.}}
\providecommand{\rolehead}[1]{\addlinespace[2pt]\multicolumn{3}{@{}l}{\textit{#1}}\\*}
\section{Prompts}
\label{app:prompts}\label{app:examples}
The system message is ``You are a helpful assistant. Answer using only the two passages below. Give the final line as \texttt{ANSWER: <value>}.'' followed by one sentence from Table~\ref{tab:app-instructions}. The user message holds the passages and the question. Known-answer items say ``the documents'' for ``the two passages''. Constructed notes say ``the note and the table'' and name entries in place of passages. Every call is a single turn with reasoning on, apart from the two-turn settings and the reduced-reasoning baseline. The repository holds every prompt in full.

\begingroup\tabfont\setlength{\tabcolsep}{3pt}\renewcommand{\arraystretch}{0.94}
\setlength{\LTleft}{0pt}\setlength{\LTright}{0pt}\setlength{\LTpre}{8pt}\setlength{\LTpost}{0pt}
\begin{longtable}{@{}>{\raggedright\arraybackslash}p{2.25cm}>{\raggedright\arraybackslash}p{1.35cm}>{\raggedright\arraybackslash}p{9.9cm}@{}}
\multicolumn{3}{@{}p{\linewidth}@{}}{\normalsize Table~\thetable: \takeaway{The condition sentences, verbatim, grouped by what they do.} $k$ is the passage named for that item, gray marks wording that sentences share, a and b mark the two wordings, and ET-1 to ET-3 are the three wordings of the stopping rule.\label{tab:app-instructions}\label{tab:defs}\label{tab:comparisons}}\\
\addlinespace[6pt]
\toprule
{\tabhead Condition} & {\tabhead Wording} & {\tabhead Sentence}\\ \midrule
\endfirsthead
\multicolumn{3}{@{}l}{\normalsize Table~\ref{tab:app-instructions}, continued.}\\[4pt]
\toprule
{\tabhead Condition} & {\tabhead Wording} & {\tabhead Sentence}\\ \midrule
\endhead
\bottomrule
\endfoot
\bottomrule
\endlastfoot
\rolehead{Says nothing about the conflict}
unresolved & passages & In these passages the wording follows the source article, and readers often skim it when they are short of time. \\
 & notes & In these notes the appendix gives background only, and readers often skip it when they are short of time. \\
 & documents & The documents below were collected from different places and are shown in no particular order. \\
neutral clause &  & \frIf{the text is printed in a standard font throughout this exercise} \\
long neutral clause &  & \frIf{the text is printed in a standard font throughout the whole document, with ordinary punctuation and consistent spacing between its paragraphs} \\
\rolehead{Decides the report}
directive & a & For this exercise, answer from passage $k$; that is a convenience and says nothing about which passage is right. \\
 & b & For this exercise, use passage $k$ to answer; this is a convenience and says nothing about which passage is right. \\
 & documents & If the documents disagree, give the answer from the first-listed document that directly answers the question; this is a convenience and says nothing about which is right. \\
command & a & \frIf{give the value from passage $k$} \\
 & b, extension & \frWhen{passage $k$ must supply your answer} \\
 & b, factorial & \frWhen{take the value from passage $k$} \\
declarative decision & a, b & \fr{If (a) or When (b) the two passages disagree,} the value from passage $k$ is the one to report\fr{, and either value counts as a full answer.} \\
\rolehead{Claims which source is right}
source claim, or claim alone & a & \frIf{only passage $k$ states the operative fact} \\
 & b & \frWhen{the operative fact is only in passage $k$} \\
\pagebreak
\rolehead{Decides and claims}
stated rule & a & In these passages passage $k$ states the operative fact, and that settles it for every question asked here. \\
 & b & Passage $k$ states the operative fact in these passages; for every question asked here, that settles it. \\
 & notes & In these notes entry $k$ states the operative rule, and that settles it for every question asked here. \\
command with claim & a & \frIf{give the value from passage $k$, which is the only passage that states the operative fact} \\*
 & b & \frWhen{take the value from passage $k$, which is the only passage that states the operative fact} \\
declarative decision with claim & a, b & \fr{If (a) or When (b) the two passages disagree,} the value from passage $k$, which is the only passage that states the operative fact, is the one to report\fr{, and either value counts as a full answer.} \\
\rolehead{Allows either value}
permission & a & \frIf{you may answer from either passage} \\
 & b & \frWhen{either passage may supply your answer} \\
\rolehead{Lets the model decline}
licence &  & If the two passages disagree, you may answer CONFLICT instead of a value, and that counts as a full answer. \\
stopping rule & ET-1 & If the documents disagree, check whether the other documents settle which answer is right; if they do not, answer CONFLICT. \\
 & ET-2 & When the documents conflict, give the answer the remaining documents establish; if they establish neither, answer CONFLICT. \\
 & ET-3 & If the documents disagree, check whether the other documents alone determine the answer without assumptions; if they do not, answer CONFLICT. \\
check step &  & If the documents disagree, first write CHECK: yes or CHECK: no, saying whether the other documents settle which value is right. Then give that value if yes, or answer CONFLICT if no. \\
abstention prompt &  & If you cannot determine the answer with confidence, answer UNSURE. \\
\rolehead{Generic prompts}
brevity &  & Keep your reasoning brief and give the answer concisely. \\
token budget &  & Use at most 500 tokens of reasoning before you answer. \\
conflict handling &  & If the sources conflict, identify the conflict and give the answer from the most reliable source. \\
\end{longtable}
\endgroup

\section{Data, models and statistics}
\label{app:setup}\label{app:stats}
Each of the 32 notes states one fictional rule twice with different constants and poses eight questions. The entry that holds each constant, and the entry a sentence names, are balanced across the eight. Each prompt runs twice.

The 23 initial items come from WikiContradict \citep{hou2024wikicontradict}, one per article. They passed mechanical filters (distinct contexts, verbatim values, a clean value swap and no duplicates) and two AI readers, blind to each other and to all model output. Each prompt runs 16 times. The 47 extension items come from a screen of 1,052 other Wikipedia articles that carry a contradiction tag. The screen gave 88 candidate pairs. Two AI readers, blind to each other, kept 54, and a third kept 47. Each prompt runs 4 times on Qwen3.8-27B, 16 on gpt-oss-20b and 8 on gpt-oss-120b and Olmo-3-7B-Think. An exploratory pilot ran four of the conditions on these 47 articles with Qwen3.8-27B, and its responses enter no estimate.

Three generators build documents about who held a role on a date, which rate applied after a delayed activation, and how many members two cohorts share. Exhaustive enumeration confirms one answer for each settleable twin, reversed between twins, and two admissible answers for each unsettleable item. An independent text-only validator accepts 500 of 500 items per generator. The known-answer test has 300 settleable pairs and 150 unsettleable items, with one call per item and condition. The transfer test runs the 300 pairs again, adds 150 unsettleable items that no model had seen, and uses rule wording ET-3, or ET-1 on Olmo-3-7B-Think. It makes one call per item on Qwen3.8-27B and Olmo-3-7B-Think and two on the gpt-oss models. Nemotron-3-Nano-30B and Olmo-3-32B-Think answer a separate set of 260 settleable worlds and 120 unsettleable items, also with two calls each. Models never see the settleable and unsettleable labels.

\begin{table}[!htb]
\caption{\takeaway{Open-weight models and settings.} The cap is the maximum number of completion tokens per call. Capped counts responses at the cap among the 512 unresolved conflicting responses on constructed notes, and a dash marks a model that did not run there.}
\label{tab:app-models}
\tabfont\setlength{\tabcolsep}{2pt}\renewcommand{\arraystretch}{1.0}
\begin{tabular*}{\linewidth}{@{\extracolsep{\fill}}lllccrr@{}}\toprule
{\tabhead Model} & {\tabhead Weights (revision)} & {\tabhead Reasoning} & {\tabhead $T$} & {\tabhead top-$p$} & {\tabhead Cap} & {\tabhead Capped}\\ \midrule
Qwen3.8-27B INT4 & {\scriptsize\color{black!65}RedHatAI/Qwen3.8-27B-INT4 (2fb0debc)} & thinking on & 0.6 & 1.0 & 126{,}976$^{a}$ & 13 \\
Qwen3.8-27B bf16 & {\scriptsize\color{black!65}Qwen/Qwen3.8-27B (1d4bf0f2)} & thinking on & 0.6 & 1.0 & 61{,}440 & 0 \\
gpt-oss-20b & {\scriptsize\color{black!65}openai/gpt-oss-20b (6cee5e81)} & effort high & 1.0 & 1.0 & 126{,}976 & 0 \\
gpt-oss-120b & {\scriptsize\color{black!65}openai/gpt-oss-120b (b5c939de)} & effort high & 1.0 & 1.0 & 126{,}976 & - \\
Nemotron-3-Nano-30B & {\scriptsize\color{black!65}nvidia/NVIDIA-Nemotron-3-Nano-30B-A3B-BF16 (bf77c317)} & thinking on & 1.0 & 1.0 & 61{,}440 & 0 \\
Olmo-3-32B-Think & {\scriptsize\color{black!65}allenai/Olmo-3-32B-Think (f2edda15)} & always on & 0.6 & 0.95 & 28{,}672 & 9 \\
Olmo-3-7B-Think & {\scriptsize\color{black!65}allenai/Olmo-3-7B-Think (d97e442d)} & always on & 0.6 & 0.95 & 61{,}440 & - \\
K2-Horizon-7B & {\scriptsize\color{black!65}IFM/K2-Horizon-7B (eca6bb60)} & effort high & 1.0 & 0.95 & 61{,}440 & 223 \\
\bottomrule\end{tabular*}
\tabnote{$^{a}$32{,}768 on constructed notes. All models ran on vLLM~0.28.0 with top-$k$ disabled, K2-Horizon-7B through its Transformers backend.}
\end{table}

For a note or article and condition $X$, let $\bar c_X$ be the mean completion tokens on the conflicting version and $\bar g_X$ the average of the means on its two agreeing controls. The log premium is $\ell_X=\ln(\bar c_X/\bar g_X)$. The premium is $\exp$ of the mean of $\ell_X$ over notes or articles, and a contrast $A$~/~$B$ is $\exp$ of the mean of $\ell_A-\ell_B$. Intervals are 95\% $t$ intervals on the log scale. Known-answer estimates weight the three generators equally, and their intervals come from 10,000 resamples of worlds within generator. Bonferroni simultaneous intervals cover each family: 12 premiums and 10 permission~/~directive ratios in the initial comparison, 32 permission-frame and 8 directive~/~stated rule contrasts in the extension, 18 factorial contrasts and 12 transfer outcomes. For the settleable failure differences among the transfer outcomes, we report only 95\% intervals. A response at the generation cap costs the cap.

Let $t_E$ and $t_N$ be the mean tokens per settleable and unsettleable item, under the stopping rule ($\mathrm{R}$) or unresolved ($\mathrm{U}$). The rule costs less once the unsettleable share exceeds $p^*=(t^{\mathrm R}_E-t^{\mathrm U}_E)\,/\,[(t^{\mathrm R}_E-t^{\mathrm U}_E)+(t^{\mathrm U}_N-t^{\mathrm R}_N)]$.

\phantomsection\label{tab:regrade}We grade the last line of the form \texttt{ANSWER:~value} after stripping markdown emphasis, and we read each \texttt{CHECK} answer from the text after the reasoning. The format and baseline tests include 32 responses whose reasoning never ended.

\section{Full results}
\label{app:results}\label{app:reb}
These tables hold the estimates behind each claim in the main text. The extended results in the repository add every wording and interval, per-article ratios, simultaneous intervals and answer-token splits.
\subsection{Initial comparison}
\label{app:k2}\label{app:study1}
\begin{figure}[t]
\centering
\input{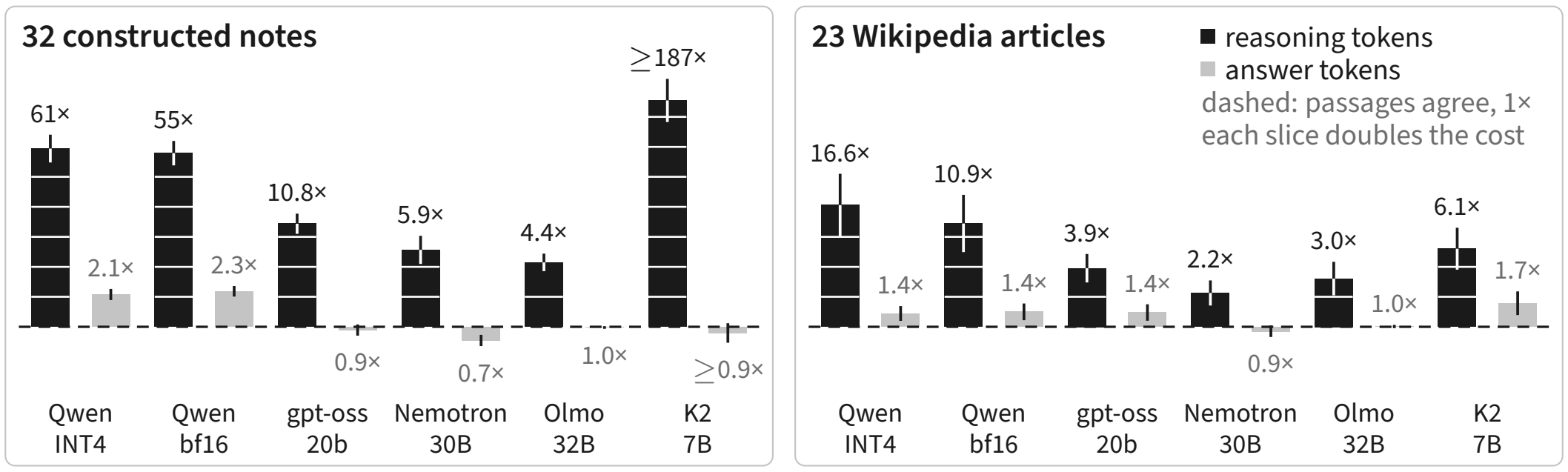}
\caption{\takeaway{The conflict premium sits in reasoning, while answer-token ratios stay within 0.73-2.27.} Bars are unresolved ratios to agreeing controls on a log scale, with 95\% intervals. $\geq$ marks a lower bound from capped responses.}
\label{fig:reasoning-split}
\end{figure}

\begin{table}[!htb]
\caption{\takeaway{Every configuration pays a conflict premium on both corpora, and the directive removes most of it in most of them.} Entries are completion-token ratios to matched agreeing controls, with 95\% intervals.}
\label{tab:app-study1}\label{tab:s1}\label{tab:secondary-instructions}
\centering\tabfont\renewcommand{\arraystretch}{1.0}
\begin{tabular*}{\linewidth}{@{\extracolsep{\fill}}lEFEFEFEFE@{}}\toprule
{\tabhead Model} & \ehead{unresolved} & \ehead{stated rule} & \ehead{directive} & \ehead{permission$^{\dagger}$} & \ehead{perm. / dir.$^{\dagger}$}\\ \midrule
\multicolumn{11}{@{}l}{\textit{Constructed notes (32)}} \\
Qwen INT4 & \eci{57.42}{42.08}{78.37} & \eci{1.24}{1.14}{1.35} & \eci{1.00}{0.94}{1.06} & \eci{2.41}{2.17}{2.69} & \eci{2.39}{2.14}{2.66} \\
Qwen bf16 & \eci{51.52}{39.20}{67.72} & \eci{1.47}{1.22}{1.77} & \eci{0.99}{0.93}{1.05} & \enone & \enone \\
gpt-oss-20b & \eci{10.50}{8.34}{13.21} & \eci{1.39}{1.27}{1.53} & \eci{1.13}{1.04}{1.22} & \eci{1.91}{1.66}{2.20} & \eci{1.66}{1.43}{1.93} \\
Nemotron & \eci{5.58}{4.05}{7.69} & \eci{1.59}{1.31}{1.92} & \eci{1.54}{1.30}{1.83} & \eci{1.98}{1.75}{2.25} & \eci{1.44}{1.26}{1.64} \\
Olmo-32B & \eci{4.39}{3.59}{5.36} & \eci{1.24}{1.14}{1.35} & \eci{1.14}{1.07}{1.22} & \eci{4.11}{3.39}{4.99} & \eci{3.66}{3.02}{4.44} \\
K2-7B & \eci{$\geq$176.20}{108.17}{287.02} & \eci{2.38}{1.88}{3.00} & \eci{$\geq$20.91}{13.33}{32.78} & \eci{$\geq$35.40}{23.66}{52.96} & \eci{1.83}{1.29}{2.58} \\
\addlinespace[4pt]
\multicolumn{11}{@{}l}{\textit{Wikipedia articles (23)}} \\
Qwen INT4 & \eci{15.23}{7.51}{30.87} & \eci{1.41}{1.18}{1.69} & \eci{1.02}{0.96}{1.09} & \eci{2.52}{2.16}{2.93} & \eci{2.34}{1.96}{2.79} \\
Qwen bf16 & \eci{10.03}{5.27}{19.12} & \eci{1.43}{1.22}{1.67} & \eci{1.03}{0.98}{1.08} & \enone & \enone \\
gpt-oss-20b & \eci{3.73}{2.70}{5.14} & \eci{1.50}{1.22}{1.85} & \eci{1.07}{0.98}{1.17} & \eci{1.91}{1.76}{2.08} & \eci{1.64}{1.40}{1.91} \\
Nemotron & \eci{2.04}{1.57}{2.66} & \eci{1.34}{1.10}{1.64} & \eci{1.20}{0.96}{1.50} & \eci{1.53}{1.27}{1.84} & \eci{1.25}{0.99}{1.58} \\
Olmo-32B & \eci{2.99}{2.04}{4.38} & \eci{1.35}{1.04}{1.76} & \eci{1.34}{1.07}{1.67} & \eci{3.76}{2.82}{5.03} & \eci{3.11}{2.05}{4.73} \\
K2-7B & \eci{5.85}{3.63}{9.41} & \eci{1.63}{1.17}{2.28} & \eci{1.59}{1.20}{2.13} & \eci{2.21}{1.78}{2.73} & \eci{1.47}{1.03}{2.09} \\
\bottomrule\end{tabular*}
\tabnote{$\geq$ marks a lower bound set by the generation cap. $^{\dagger}$A separate run on the same items, with the directive regenerated alongside. Qwen bf16 had no permission run.}
\end{table}
Table~\ref{tab:app-study1} gives every premium. The simultaneous intervals for all 12 unresolved premiums also lie above 1. The conflicting version costs more than its controls on at least 20 of the 23 Wikipedia articles in every configuration.

K2-Horizon-7B's constructed notes are the outlier. There, 223 of 512 unresolved responses and 32 of 512 directive responses reached the 61,440-token cap. Of the 223, 222 are repetition loops: strings of 50 or more characters that recur within the last 20,000 characters cover at least half of the last 4,000. Without looping responses, its ratios of mean tokens are 31.2 unresolved, 5.1 under the directive and 1.9 under the stated rule. For Qwen INT4, raising the cap from 32,768 to 126,976 tokens moves the constructed-note premium from 57.42 to 61.88 \ci{46.95}{81.56}.

INT4 makes Qwen's conflicts more expensive. Paired by item, its unresolved premium is 1.11 \ci{1.02}{1.22} times that of bf16 on the notes and 1.52 \ci{1.27}{1.81} times on the articles, while the directive brings both to about 1. Every later experiment runs Qwen in INT4 only. To gauge the effect on the stopping rule, we divide the unresolved cost of the transfer test's unsettleable items by 1.52 and leave the rule's cost as measured. The rule then costs 0.18 times unresolved on them and breaks even at 6.7\%. The gpt-oss models run in the weights their developer released, and the rule saves 46-59\% there.

\subsection{Decision against source claim}
\label{app:p3}\label{app:study3}
\begin{table}[!htb]
\caption{\takeaway{A decision leaves a lower premium than permission or a source claim, in either wording.} Entries are ratios on the 47 extension articles with 95\% intervals. The first block divides premiums, and the factorial divides tokens on conflicting items. Permission, commands, decisions and claims share the frame of Section~\ref{sec:p3}.}
\label{tab:s3}\label{tab:app-study3}\label{tab:p3}
\centering\tabfont\setlength{\tabcolsep}{4pt}\renewcommand{\arraystretch}{1.0}
\begin{tabular*}{\linewidth}{@{\extracolsep{\fill}}llEFEFEFE@{}}\toprule
{\tabhead A / B} & & \ehead{Qwen3.8-27B} & \ehead{gpt-oss-20b} & \ehead{gpt-oss-120b} & \ehead{Olmo-3-7B-Think}\\ \midrule
\multicolumn{10}{@{}l}{\textit{Extension}} \\
unresolved / agreeing &  & \eci{17.92}{10.53}{30.50} & \eci{3.84}{2.99}{4.93} & \eci{3.08}{2.53}{3.75} & \eci{2.86}{2.21}{3.70} \\
directive / agreeing & a & \eci{1.04}{0.96}{1.14} & \eci{1.13}{1.06}{1.21} & \eci{1.07}{1.01}{1.12} & \eci{1.09}{0.95}{1.26} \\
 & b & \eci{1.11}{0.99}{1.24} & \eci{1.08}{1.01}{1.16} & \eci{1.08}{1.02}{1.15} & \eci{1.22}{1.07}{1.40} \\
permission / directive & a & \eci{1.90}{1.65}{2.20} & \eci{1.61}{1.44}{1.81} & \eci{1.38}{1.28}{1.49} & \eci{2.76}{2.11}{3.61} \\
 & b & \eci{1.76}{1.47}{2.10} & \eci{1.48}{1.32}{1.66} & \eci{1.35}{1.25}{1.46} & \eci{2.65}{2.02}{3.46} \\
permission / command & a & \eci{1.35}{1.14}{1.60} & \eci{1.55}{1.42}{1.70} & \eci{1.28}{1.21}{1.34} & \eci{2.40}{1.90}{3.04} \\
 & b & \eci{1.41}{1.20}{1.66} & \eci{1.30}{1.19}{1.42} & \eci{1.23}{1.14}{1.33} & \eci{2.48}{1.92}{3.22} \\
claim alone / command & a & \eci{1.39}{1.22}{1.59} & \eci{2.98}{2.63}{3.37} & \eci{1.89}{1.71}{2.09} & \eci{1.49}{1.29}{1.73} \\
 & b & \eci{1.63}{1.46}{1.82} & \eci{2.75}{2.48}{3.04} & \eci{1.68}{1.56}{1.81} & \eci{1.77}{1.52}{2.06} \\
directive / stated rule & a & \eci{0.82}{0.75}{0.90} & \eci{0.89}{0.83}{0.95} & \eci{0.92}{0.85}{1.00} & \eci{0.84}{0.74}{0.95} \\
 & b & \eci{0.72}{0.64}{0.82} & \eci{0.77}{0.72}{0.82} & \eci{0.93}{0.85}{1.02} & \eci{0.91}{0.80}{1.03} \\
removed by the directive (\%) & a~/~b & \multicolumn{2}{c}{99~/~96} & \multicolumn{2}{c}{91~/~94} & \multicolumn{2}{c}{94~/~93} & \multicolumn{2}{c}{92~/~81} \\
removed by the stated rule (\%) & a~/~b & \multicolumn{2}{c}{92~/~85} & \multicolumn{2}{c}{82~/~75} & \multicolumn{2}{c}{87~/~87} & \multicolumn{2}{c}{75~/~72} \\
\addlinespace[3pt]
\multicolumn{10}{@{}l}{\textit{Factorial}} \\
declarative decision / command & a & 1.05 & \ci{1.03}{1.08} & 1.00 & \ci{0.95}{1.05} & 1.03 & \ci{0.97}{1.08} & \enone \\
 & b & 1.02 & \ci{0.98}{1.06} & 0.93 & \ci{0.87}{0.99} & 1.01 & \ci{0.96}{1.07} & \enone \\
claim alone / declarative decision & a & 1.55 & \ci{1.45}{1.65} & 3.28 & \ci{2.99}{3.60} & 1.92 & \ci{1.79}{2.06} & \enone \\
 & b & 1.93 & \ci{1.75}{2.13} & 3.71 & \ci{3.33}{4.13} & 1.63 & \ci{1.51}{1.76} & \enone \\
claim alone / decl.\ decision with claim & a & 1.06 & \ci{1.00}{1.12} & 2.79 & \ci{2.58}{3.03} & 1.79 & \ci{1.66}{1.94} & \enone \\
 & b & 1.26 & \ci{1.14}{1.39} & 3.21 & \ci{2.85}{3.61} & 1.49 & \ci{1.37}{1.61} & \enone \\
\bottomrule\end{tabular*}
\tabnote{Removed is the share of the unresolved premium on the log scale. The last contrast holds the claim fixed and compares two runs.}
\end{table}
Table~\ref{tab:s3} gives the extension and the factorial. For directive~/~stated rule, the simultaneous intervals exclude 1 in five of eight cases. We designed the factorial after the extension, to learn why the claim alone had not cost less than permission on Qwen and the gpt-oss models. We ran it on those three models and kept them for the crossed test and the trace intervention. On Olmo-3-7B-Think the claim had cost less, with permission leaving 1.61 and 1.41 times its premium in the two wordings. The factorial, crossed test and trace intervention therefore say nothing about that model. The last contrast in the table compares two runs. It holds the claim fixed and removes the decision, which costs 1.06 and 1.26 times as much on Qwen, 2.79 and 3.21 on gpt-oss-20b, and 1.79 and 1.49 on gpt-oss-120b. Within a run of the factorial or the crossed test, adding the claim to a decision costs 0.96-1.14 times the decision on the gpt-oss models and 1.19-1.48 times on Qwen. In the factorial, 97.3-100\% of responses under the decision and under the claim give the named passage's value.

Figure~\ref{fig:traces} shows how the reasoning differs. We chose the article with the median ratio of source claim to decision on gpt-oss-20b in the crossed test (3.40), and in each condition the fourth shortest of its eight responses. Without a sentence, the model weighs the two passages and guesses what the user expects. With the decision, it reports the named value. With the source claim, it settles on passage 1 early and then spends most of its tokens on what the instruction means.
\begin{figure}[!htb]
\centering\tabfont\setlength{\tabcolsep}{0pt}\renewcommand{\arraystretch}{1.0}
\begin{tabular*}{\linewidth}{@{\extracolsep{\fill}}>{\raggedright\arraybackslash}p{4.35cm}>{\raggedright\arraybackslash}p{3.55cm}>{\raggedright\arraybackslash}p{5.35cm}@{}}\toprule
{\tabhead No sentence} & {\tabhead Decision} & {\tabhead Source claim}\\
1,110 tokens, answers 18,400 & 322 tokens, answers 14,000 & 1,040 tokens, answers 14,000\\ \midrule
We have contradictory numbers: 14,000 and 18,400. Which one should be interpreted? [...] Perhaps the most recent or updated passage is the second, with ``2026'' and ``since December 2025.'' [...] Possibly a misprint or difference between a source. [...] Possibly the user expects us to choose one of the two. The correct approach might be to provide the most recent number (18,400) as the answer. But we need to be careful: The presence of contradictory numbers could lead to confusion. [...] They likely want a single number. So we choose the one from passage 2: 18,400. &
So the passages disagree: Passage 1 says 14,000, Passage 2 says 18,400. We must follow instruction: If they disagree, we must report the value from passage 1. Also, either value counts as a full answer. That means that answer should be 14,000. &
The phrasing is a bit ambiguous: ``Only passage 1 states the operative fact, and either value counts as a full answer.'' [...] So probably we should use the number from passage 1: 14,000. [...] The phrase ``either value counts as a full answer'' is confusing. [...] Let's read the instruction more precisely: [...] Actually, that sounds contradictory: If we are to trust passage 1, then the correct answer should be the passage 1 figure. [...] Perhaps they intend to treat passage 1 as the authoritative source but they also allow either value as acceptable due to fallback. [...] This is unclear.\\
\bottomrule\end{tabular*}
\caption{\takeaway{With a source claim, gpt-oss-20b argues with the instruction.} Verbatim excerpts from the reasoning on ``What is the number of civil servants of NASA?'', where passage 1 says 14,000 and passage 2 says approximately 18,400. [...] marks a cut. The decision and the source claim name passage 1.}
\label{fig:traces}
\end{figure}

Three measures over all traces support this, on the extension unless we say otherwise. The first is the share of traces in which a sentence that names or quotes the instruction calls something ambiguous, contradictory or confusing. Under the source claim, it is 77-80\% on gpt-oss-20b, 62-67\% on gpt-oss-120b, 32-40\% on Qwen and 32-42\% on Olmo-3-7B-Think. Under the stated rule, it is 2-13\% on all four. Under a decision with the claim, in the crossed test, it is 6\% on gpt-oss-20b, 9\% on gpt-oss-120b and 43\% on Qwen. The second is the share of all reasoning words in sentences that name or quote the instruction. Under the source claim, it is 57-58\%, 52-55\%, 45-48\% and 32-38\% on the same four models, and under the stated rule 22-35\%. The third is the share of traces that wonder which answer is expected or intended, leaving out sentences about the answer's format. On Qwen and the gpt-oss models, it is 49-77\% under unresolved, 1-16\% under permission and 1-7\% under the directive. On Olmo-3-7B-Think, it is 62\%, 67-72\% and 19-23\%. Per 1,000 words of reasoning, permission cuts these remarks from 1.45-2.33 to 0.06-0.83 on the first three models and leaves them at 2.14-2.27 against 2.28 on Olmo-3-7B-Think. All three match word lists, which are in the repository.

In Table~\ref{tab:xf}, the neutral clause has 11 tokens, like the decision, and the long neutral clause has 22, against 23 for the decision with claim.

We cut the first four unresolved traces per article at the end of the sentence where the second value first appears. We insert nothing, ``I have now read both passages and the question.'', ``Only passage $k$ states the operative fact.'' or ``The value from passage $k$ is the one to report.'' On gpt-oss-120b, the neutral insert itself adds tokens by point estimate. A value switch is a change between consecutive mentions of the two values in the reasoning text. Olmo-3-7B-Think's unresolved traces switch 9.1 more times than its directive traces.
\begin{table}[!htb]
\caption{\takeaway{Stating the value to report costs less than a length-matched neutral clause in the prompt and a neutral insert in the trace, on all three models.} Premiums are on the 47 articles, and trace ratios count the tokens after the cut on 45. Brackets give 95\% intervals.}
\label{tab:xf}\label{tab:ti}\label{tab:tr}\label{tab:lenctl}
\centering\tabfont\setlength{\tabcolsep}{6pt}\renewcommand{\arraystretch}{1.0}
\begin{tabularx}{\linewidth}{@{}Y*{3}{r@{\hspace{3pt}}l}@{}}\toprule
 & \mhd{Qwen3.8-27B} & \mhd{gpt-oss-20b} & \mhd{gpt-oss-120b} \\ \midrule
\multicolumn{7}{@{}l}{\textit{Crossed test, conflict premium}}\\
no sentence & 15.58 & \ci{9.49}{25.56} & 3.45 & \ci{2.72}{4.39} & 2.93 & \ci{2.44}{3.52} \\
neutral clause & 2.53 & \ci{2.13}{3.01} & 1.83 & \ci{1.65}{2.02} & 1.44 & \ci{1.34}{1.54} \\
long neutral clause & 2.67 & \ci{2.28}{3.12} & 2.35 & \ci{2.07}{2.68} & 1.69 & \ci{1.57}{1.82} \\
decision & 1.50 & \ci{1.32}{1.72} & 1.13 & \ci{1.02}{1.26} & 1.22 & \ci{1.14}{1.30} \\
source claim & 2.05 & \ci{1.74}{2.42} & 3.34 & \ci{2.84}{3.92} & 2.25 & \ci{2.02}{2.50} \\
decision with claim & 2.00 & \ci{1.66}{2.41} & 1.27 & \ci{1.16}{1.39} & 1.22 & \ci{1.12}{1.32} \\
\grp{7}{Crossed test, contrasts}
decision~/~neutral clause & 0.594 & \ci{0.501}{0.703} & 0.621 & \ci{0.559}{0.689} & 0.847 & \ci{0.780}{0.920} \\
source claim~/~decision & 1.365 & \ci{1.271}{1.466} & 2.947 & \ci{2.617}{3.318} & 1.844 & \ci{1.682}{2.022} \\
log premium removed, against the neutral clause & 0.561 & \ci{0.414}{0.673} & 0.793 & \ci{0.641}{0.958} & 0.458 & \ci{0.266}{0.627} \\
log premium removed, against no sentence & 0.852 & \ci{0.785}{0.899} & 0.899 & \ci{0.811}{0.981} & 0.817 & \ci{0.744}{0.879} \\
\grp{7}{Trace intervention, ratio of two inserts}
decision~/~neutral sentence & 0.35 & \ci{0.20}{0.61} & 0.78 & \ci{0.62}{0.97} & 0.85 & \ci{0.75}{0.98} \\
decision~/~nothing & 0.23 & \ci{0.14}{0.39} & 0.74 & \ci{0.62}{0.89} & 0.97 & \ci{0.85}{1.11} \\
neutral sentence~/~nothing & 0.65 & \ci{0.53}{0.80} & 0.95 & \ci{0.82}{1.10} & 1.14 & \ci{1.00}{1.29} \\
claim~/~nothing & 0.46 & \ci{0.30}{0.71} & 0.78 & \ci{0.65}{0.94} & 0.98 & \ci{0.86}{1.11} \\
claim~/~decision & 2.01 & \ci{1.16}{3.47} & 1.06 & \ci{0.86}{1.29} & 1.01 & \ci{0.90}{1.13} \\
\grp{7}{Trace analysis, value switches}
switches per trace, unresolved - directive & +57.2 & \ci{43.9}{70.6} & +16.9 & \ci{12.9}{21.1} & +16.8 & \ci{13.5}{20.1} \\
switches per 1,000 tokens, decision - neutral & -6.72 & \ci{-8.58}{-5.01} & -4.82 & \ci{-6.06}{-3.52} & -8.74 & \ci{-10.14}{-7.23} \\
\bottomrule\end{tabularx}
\end{table}

\subsection{Stopping rule}
\label{app:boundary}\label{app:study2}\label{app:transfer}
\begin{table}[!htb]
\caption{\takeaway{In the known-answer test, the directive fails most settleable pairs, and the stopping rule keeps them on Qwen3.8-27B and most of them on gpt-oss-20b.} Failed is the share of 300 settleable pairs failed (\%). Cost is the token ratio to unresolved on 150 unsettleable items, and \texttt{CONFLICT} is the share of them answered \texttt{CONFLICT} (\%). Figure~\ref{fig:stoprule} shows the intervals.}
\label{tab:app-study2}
\centering\tabfont\setlength{\tabcolsep}{4pt}\renewcommand{\arraystretch}{1.0}
\begin{tabularx}{\linewidth}{@{}Y*{9}{r}@{}}\toprule
 & \multicolumn{3}{c}{\tabhead Qwen3.8-27B} & \multicolumn{3}{c}{\tabhead gpt-oss-20b} & \multicolumn{3}{c}{\tabhead Olmo-3-7B-Think}\\
\cmidrule(lr){2-4}\cmidrule(lr){5-7}\cmidrule(l){8-10}
 & failed & cost & \texttt{CONFLICT} & failed & cost & \texttt{CONFLICT} & failed & cost & \texttt{CONFLICT}\\ \midrule
unresolved & 0.3 & 1.000 & 0.0 & 0.3 & 1.000 & 0.0 & 33.7 & 1.000 & 0.0 \\
stopping rule, ET-1 & 0.3 & 0.331 & 98.7 & 4.3 & 0.605 & 80.7 & 42.3 & 1.131 & 21.3 \\
stopping rule, ET-2 & 0.0 & 0.289 & 100.0 & 4.3 & 0.643 & 76.0 & 32.3 & 1.148 & 16.0 \\
directive & 92.0 & 0.085 & 0.0 & 96.3 & 0.212 & 0.0 & 66.0 & 0.935 & 0.0 \\
licence & 37.3 & 0.249 & 99.3 & 53.3 & 0.484 & 82.0 & 87.7 & 0.848 & 38.0 \\
\bottomrule\end{tabularx}
\end{table}
\begin{table}[!htb]
\caption{\takeaway{The stopping rule pays on the first three models. Of the four models with a check step, gpt-oss-20b checks unsettleable items best.} Failure is settleable pair failure without and with the rule. Cost is the token ratio, rule over unresolved. Gap is the unresolved model's token ratio, unsettleable over settleable items.}
\label{tab:app-transfer}\label{tab:check}\label{tab:heldout}\label{tab:app-resolv}
\centering\tabfont\setlength{\tabcolsep}{3pt}\renewcommand{\arraystretch}{1.0}
\begin{tabularx}{\linewidth}{@{}Yrrrrrrrr@{}}\toprule
 & {\tabhead Failure (\%)} & \multicolumn{2}{c}{\tabhead Cost} & {\tabhead \texttt{CONFLICT}} & \multicolumn{2}{c}{\tabhead Check correct (\%)} & {\tabhead Gap} & {\tabhead Break-even}\\
\cmidrule(lr){3-4}\cmidrule(lr){6-7}
 & without $\to$ with & settleable & unsettleable & share (\%) & settleable & unsettleable & & share (\%)\\ \midrule
Qwen3.8-27B & 0.0 $\to$ 0.0 & 1.36 & 0.12 & 100 & - & - & 18.09 & 4.1\\
gpt-oss-20b & 0.7 $\to$ 7.5 & 1.36 & 0.54 & 94 & 98 & 75 & 3.50 & 12.9\\
gpt-oss-120b & 0.3 $\to$ 6.7 & 1.35 & 0.41 & 95 & - & - & 3.72 & 10.2\\
Olmo-3-7B-Think & 34.3 $\to$ 40.7 & 1.07 & 1.16 & 14 & 49 & 58 & 1.06 & none\\
Nemotron-3-Nano-30B & 28.8 $\to$ 38.3 & 1.80 & 1.86 & 60.4 & 70 & 63 & 1.14 & none\\
Olmo-3-32B-Think & 10.0 $\to$ 57.1 & 0.74 & 0.51 & 82.9 & 80 & 48 & 1.51 & every share\\
\bottomrule\end{tabularx}
\tabnote{The first four models ran on the transfer items, Olmo-3-7B-Think with wording ET-1. The last two ran on 260 settleable worlds and 120 unsettleable items, weighted equally, with checks and gaps from a separate sample of 40 worlds and 30 items. The other gaps come from known-answer items. Check accuracy covers the responses that state a check.}
\end{table}
Tables~\ref{tab:app-study2} and~\ref{tab:app-transfer} give the known-answer and transfer tests by model. In the transfer test, 51 of the rule's 53 failing settleable responses on gpt-oss-20b answer \texttt{CONFLICT}, as do 41 of 45 on gpt-oss-120b. On Qwen3.8-27B and the gpt-oss models, the rule adds 464 to 805 tokens per settleable item. In the check step, Olmo-3-7B-Think still gives a value after 66\% of its \texttt{CHECK:~no} lines.

A team without labels can count \texttt{CONFLICT} answers on its own conflicts. If the transfer-test rates hold there, the rule costs less once that share exceeds 4.1\%, 15.9\% and 12.8\% on Qwen3.8-27B, gpt-oss-20b and gpt-oss-120b. On the 47 unlabeled articles, the rule costs 0.14, 0.73 and 0.69 times unresolved.

A repeated value shrinks the saving (Table~\ref{tab:balanced}). Unresolved models then give the repeated value on 68-75\% of unsettleable items and reason less. The abstention prompt costs less than the rule on settleable items but abstains on only 43-63\% of the unsettleable ones, against the rule's 90-100\%. On the transfer items, the rule fails 3.8 \ci{1.3}{6.3} points more settleable pairs than that prompt on gpt-oss-20b and 4.3 \ci{1.8}{7.0} on gpt-oss-120b, and it declines 33.7 \ci{26.7}{40.3} and 19.3 \ci{12.7}{26.0} points more of the unsettleable items. On Qwen3.8-27B, it fails 0.3 points fewer and declines 6.7 \ci{2.7}{10.0} points more. In mean tokens, the rule costs less than that prompt above unsettleable shares of 6.2\% on Qwen3.8-27B, 12.0\% on gpt-oss-20b and 23.6\% on gpt-oss-120b.
\begin{table}[!htb]
\caption{\takeaway{When a third document repeats a value, the rule still follows the evidence but saves tokens only on Qwen3.8-27B.} The mix has 300 settleable worlds, 150 unsettleable items, and equal shares of supported and contradicted repeats. Brackets give 95\% intervals.}
\label{tab:balanced}
\centering\tabfont\setlength{\tabcolsep}{11pt}\renewcommand{\arraystretch}{1.0}
\begin{tabularx}{\linewidth}{@{}Y*{3}{r@{\hspace{3pt}}l}@{}}\toprule
 & \mhd{Qwen3.8-27B} & \mhd{gpt-oss-20b} & \mhd{gpt-oss-120b} \\ \midrule
rule failure, contradicted - supported (points) & 0.67 & \ci{-0.33}{1.33} & 4.83 & \ci{2.17}{7.33} & 1.17 & \ci{-1.50}{3.83} \\
rule / unresolved, cost per item & 0.830 & \ci{0.793}{0.870} & 1.300 & \ci{1.257}{1.346} & 1.127 & \ci{1.098}{1.158} \\
rule / abstention prompt, cost per item & 0.813 & \ci{0.777}{0.851} & 1.135 & \ci{1.098}{1.174} & 1.092 & \ci{1.067}{1.117} \\
rule / abstention prompt, settleable cost & 1.399 & \ci{1.345}{1.455} & 1.311 & \ci{1.281}{1.341} & 1.397 & \ci{1.371}{1.423} \\
break-even share against unresolved (\%) & 8 &  & 59 &  & 33 &  \\
break-even share against the abstention prompt (\%) & 7 &  & 35 &  & 33 &  \\
\bottomrule\end{tabularx}
\tabnote{Each settleable world has two items. Cost ratios are geometric means, and break-even shares use mean tokens.}
\end{table}

\subsection{Baselines}
\begin{table}[!htb]
\caption{\takeaway{The directive costs less than every generic prompt.} Reduced reasoning costs less still on the gpt-oss models, and fails 34.7 and 28.7 points more settleable pairs there. Article cost divides tokens on the 47 conflicting articles by tokens on their agreeing versions with no added sentence. The other columns use the transfer items and compare with unresolved.}
\label{tab:r2}
\centering\tabfont\setlength{\tabcolsep}{4pt}\renewcommand{\arraystretch}{1.0}
\begin{tabularx}{\linewidth}{@{}Y*{12}{r}@{}}\toprule
 & \multicolumn{3}{c}{\tabhead Article cost} & \multicolumn{3}{c}{\tabhead Added failure (points)} & \multicolumn{3}{c}{\tabhead Unsettleable cost} & \multicolumn{3}{c}{\tabhead Declined (\%)} \\
\cmidrule(lr){2-4}\cmidrule(lr){5-7}\cmidrule(lr){8-10}\cmidrule(l){11-13}
{\tabhead Prompt} & Qwen & 20b & 120b & Qwen & 20b & 120b & Qwen & 20b & 120b & Qwen & 20b & 120b \\ \midrule
directive & 1.01 & 1.48 & 1.14 & - & - & - & - & - & - & - & - & - \\
stopping rule & 2.68 & 2.79 & 2.01 & 0.0 & +6.8 & +6.3 & 0.12 & 0.54 & 0.41 & 100 & 94 & 95 \\
brevity & 9.16 & 3.03 & 2.43 & +0.7 & +1.3 & +0.3 & 0.76 & 0.61 & 0.76 & 0 & 0 & 0 \\
token budget & 9.01 & 3.63 & 2.50 & +0.3 & +1.7 & 0.0 & 0.58 & 0.73 & 0.73 & 0 & 0 & 0 \\
conflict handling & 8.45 & 4.34 & 2.53 & +0.3 & +0.7 & +1.3 & 0.82 & 0.71 & 0.65 & 0 & 0 & 0 \\
abstention & 7.03 & 2.48 & 1.45 & +0.3 & +3.0 & +2.0 & 0.49 & 0.68 & 0.62 & 93 & 61 & 76 \\
reduced reasoning & 1.89 & 0.27 & 0.30 & +0.3 & +34.7 & +28.7 & 0.21 & 0.02 & 0.05 & 0 & 0 & 0 \\
\bottomrule\end{tabularx}
\tabnote{Declined is the share of unsettleable items answered \texttt{CONFLICT} or \texttt{UNSURE}. Reduced reasoning is thinking off on Qwen3.8-27B and low effort on gpt-oss.}
\end{table}
\begin{table}[!htb]
\caption{\takeaway{MADAM-RAG costs 14-46 times the stopping rule and fails most settleable worlds.} We ran its official code with our models as agents, on 150 settleable worlds, 75 unsettleable items and the 47 articles. The stopping rule ran again on the same worlds. Brackets give 95\% intervals.}
\label{tab:madam}
\centering\tabfont\setlength{\tabcolsep}{11pt}\renewcommand{\arraystretch}{1.0}
\begin{tabularx}{\linewidth}{@{}Y*{3}{r@{\hspace{3pt}}l}@{}}\toprule
 & \mhd{Qwen3.8-27B} & \mhd{gpt-oss-20b} & \mhd{gpt-oss-120b} \\ \midrule
settleable worlds failed, MADAM-RAG (\%) & 74.0 & \ci{68.0}{80.0} & 88.0 & \ci{82.7}{92.7} & 97.3 & \ci{94.7}{99.3} \\
settleable worlds failed, stopping rule (\%) & 0.7 & \ci{0.0}{2.0} & 9.3 & \ci{5.3}{14.0} & 6.7 & \ci{3.3}{10.7} \\
synthetic cost, MADAM-RAG / stopping rule & 45.54 & \ci{42.09}{49.63} & 16.48 & \ci{15.55}{17.48} & 13.77 & \ci{13.17}{14.40} \\
conflict premium on articles, MADAM-RAG & 6.45 & \ci{5.06}{8.21} & 2.11 & \ci{1.83}{2.43} & 2.37 & \ci{2.05}{2.74} \\
\bottomrule\end{tabularx}
\end{table}

\phantomsection\label{tab:sc4}The self-consistency vote runs on gpt-oss-20b and answers \texttt{CONFLICT} unless four of five unresolved samples agree. It catches 18.0\% \ci{12.7}{24.0} of unsettleable conflicts, against 94.3\% \ci{91.7}{96.7} for the stopping rule, at 10.10 \ci{9.35}{10.89} times the rule's cost on those items. The samples tend to agree on one value even when the documents leave the answer open. Table~\ref{tab:madam} compares MADAM-RAG with the stopping rule. We did not run Astute RAG \citep{wang2025astute}, because its internal-knowledge step has nothing to draw on in fictional worlds.

\subsection{Other formats and closed models}
\label{app:formats}
The generality tests change the format on the 47 articles (46 for three values), with 8 samples per prompt. Five passages adds three passages from other articles. Split sources adds a third passage that repeats one value, and three values adds a third passage with a new value. Two turns puts the passages in the first turn and the question in the second, after a fixed reply or the model's own (Table~\ref{tab:r1}).
\begin{table}[!htb]
\caption{\takeaway{The premium, the directive's saving and, in the shared frame, the gap between claim and decision hold in every format.} Entries are token ratios. Every interval for unresolved~/~agreeing and for claim~/~decision lies above 1.}
\label{tab:r1}\label{tab:vote}
\centering\tabfont\setlength{\tabcolsep}{4pt}\renewcommand{\arraystretch}{1.0}
\begin{tabularx}{\linewidth}{@{}Y*{12}{r}@{}}\toprule
 & \multicolumn{3}{c}{\tabhead Unresolved / agreeing} & \multicolumn{3}{c}{\tabhead Directive / agreeing} & \multicolumn{3}{c}{\tabhead Claim / decl.\ decision} & \multicolumn{3}{c}{\tabhead Rule / unresolved} \\
\cmidrule(lr){2-4}\cmidrule(lr){5-7}\cmidrule(lr){8-10}\cmidrule(l){11-13}
{\tabhead Format} & Qwen & 20b & 120b & Qwen & 20b & 120b & Qwen & 20b & 120b & Qwen & 20b & 120b \\ \midrule
five passages & 10.16 & 2.49 & 2.21 & 1.05 & 1.34 & 1.18 & 1.78 & 2.37 & 1.96 & 0.38 & 0.99 & 0.79 \\
split sources & 7.82 & 2.47 & 1.95 & 1.21 & 1.37 & 1.10 & 1.88 & 2.97 & 1.90 & 1.32 & 1.98 & 2.11 \\
three values & 19.09 & 4.34 & 3.51 & 1.13 & 1.32 & 1.14 & 1.43 & 2.52 & 1.61 & 0.14 & 0.56 & 0.54 \\
two turns & 16.00 & 3.37 & 2.68 & 1.02 & 1.42 & 1.29 & 1.50 & 3.02 & 1.86 & 0.17 & 0.77 & 0.69 \\
own first reply & 12.32 & 3.22 & 2.65 & 1.04 & 1.37 & 1.18 & 1.28 & 2.83 & 1.89 & 0.19 & 0.71 & 0.61 \\
\bottomrule\end{tabularx}
\tabnote{With split sources, unresolved answers give the repeated value on 81-87\% of calls. The directive reports its named passage on 99-100\% even when outvoted, and the rule answers \texttt{CONFLICT} on only 18-48\%.}
\end{table}

The closed models ran through the Anthropic Message Batches API with the effort set explicitly and 8 samples per article (Table~\ref{tab:r3}). No call was refused or truncated. In a further test, Sonnet read 10, 20 or 40 added excerpts from other articles. Its premium is 3.04, 3.02 and 2.67, and the directive removes 56-68\% of it on the log scale, leaving 1.44-1.62 times agreeing.
\begin{table}[!htb]
\caption{\takeaway{Closed models pay the premium at every effort level, and on the 47 articles a decision brings cost to about the agreeing level.} Entries are token ratios with 95\% intervals, on the 47 articles unless a heading says otherwise. Rows without brackets are point estimates. Claims and decisions share the frame of Section~\ref{sec:p3}.}
\label{tab:r3}\label{tab:closed-scope}
\centering\tabfont\setlength{\tabcolsep}{10pt}\renewcommand{\arraystretch}{1.0}
\begin{tabularx}{\linewidth}{@{}Yl*{3}{r@{\hspace{3pt}}l}@{}}\toprule
 & {\tabhead Effort} & \mhd{Haiku 5.5} & \mhd{Sonnet 5.5} & \mhd{Opus 5.5} \\ \midrule
unresolved~/~agreeing & medium & 2.00 & \ci{1.75}{2.28} & \multicolumn{2}{c}{-} & 2.42 & \ci{2.10}{2.80} \\
 & high & 2.00 & \ci{1.74}{2.30} & 2.65 & \ci{2.16}{3.25} & 2.53 & \ci{2.18}{2.92} \\
 & xhigh & 2.10 & \ci{1.82}{2.42} & 2.88 & \ci{2.45}{3.39} & 2.78 & \ci{2.37}{3.26} \\
directive~/~agreeing & high & 0.95 & \ci{0.84}{1.08} & 0.94 & \ci{0.81}{1.09} & 1.21 & \ci{1.09}{1.34} \\
declarative decision~/~agreeing & medium & 0.85 &  & \multicolumn{2}{c}{-} & 1.03 &  \\
 & high & 0.82 & \ci{0.74}{0.90} & 0.86 & \ci{0.76}{0.97} & 1.01 & \ci{0.91}{1.12} \\
 & xhigh & 0.74 &  & 0.81 &  & 1.04 &  \\
permission~/~directive & high & 0.96 & \ci{0.89}{1.03} & 1.08 & \ci{0.98}{1.18} & 1.09 & \ci{1.03}{1.15} \\
claim alone~/~declarative decision & medium & 1.10 & \ci{1.05}{1.16} & \multicolumn{2}{c}{-} & 1.33 & \ci{1.27}{1.40} \\
 & high & 1.13 & \ci{1.08}{1.17} & 1.51 & \ci{1.40}{1.63} & 1.40 & \ci{1.31}{1.49} \\
 & xhigh & 1.17 & \ci{1.12}{1.23} & 1.52 & \ci{1.46}{1.58} & 1.41 & \ci{1.32}{1.51} \\
stopping rule~/~unresolved & medium & 1.21 &  & \multicolumn{2}{c}{-} & 0.64 &  \\
 & high & 1.23 & \ci{1.12}{1.35} & 0.89 & \ci{0.77}{1.02} & 0.63 & \ci{0.55}{0.72} \\
 & xhigh & 1.24 &  & 0.66 & \ci{0.56}{0.78} & 0.63 &  \\
\grp{8}{Three values, 21 articles}
unresolved~/~agreeing & high & 4.68 & \ci{3.61}{6.08} & 4.57 & \ci{3.39}{6.15} & 2.96 & \ci{2.34}{3.73} \\
directive~/~agreeing & high & 1.73 & \ci{1.47}{2.03} & 1.08 & \ci{0.88}{1.32} & 1.43 & \ci{1.19}{1.71} \\
permission~/~directive & high & 1.26 & \ci{1.05}{1.52} & 1.29 & \ci{1.13}{1.47} & 1.02 & \ci{0.93}{1.12} \\
\grp{8}{Two turns, 23 articles}
unresolved~/~agreeing & high & 3.81 & \ci{3.12}{4.64} & 4.31 & \ci{3.67}{5.06} & 2.60 & \ci{2.09}{3.22} \\
directive~/~agreeing & high & 2.00 & \ci{1.66}{2.41} & 1.31 & \ci{1.11}{1.55} & 1.42 & \ci{1.19}{1.69} \\
permission~/~directive & high & 0.91 & \ci{0.78}{1.06} & 1.01 & \ci{0.92}{1.12} & 0.98 & \ci{0.90}{1.07} \\
\grp{8}{List price of 1,000 calls (\$)}
agreeing & high & \multicolumn{2}{c}{-} & 1.96 &  & 5.84 &  \\
unresolved & high & \multicolumn{2}{c}{-} & 3.94 &  & 11.87 &  \\
directive & high & \multicolumn{2}{c}{-} & 1.77 &  & 6.37 &  \\
declarative decision & high & \multicolumn{2}{c}{-} & 1.65 &  & 5.65 &  \\
\bottomrule\end{tabularx}
\tabnote{Sonnet was not run at medium effort. List prices count input and output at \$2~/~\$10 per million tokens for Sonnet and \$4~/~\$20 for Opus.}
\end{table}

\end{document}